%% file: ReSurf-Endo.tex
\pdfoutput=1
\documentclass[letterpaper]{article}
\usepackage{aaai2027}
\usepackage[hyphens]{url}
\usepackage{graphicx}
\graphicspath{{Figures/}}
\usepackage{natbib}
\usepackage[resetlabels]{multibib}
\newcites{supp}{Supplementary References}
\usepackage{caption}
\usepackage{booktabs}
\usepackage{amsmath}
\usepackage{amssymb}
\usepackage{array}
\usepackage{multirow}
\usepackage{algorithm}
\usepackage{algorithmic}
\newcolumntype{L}[1]{>{\raggedright\arraybackslash}p{#1}}

\newcommand{\ours}{ReSurf-Endo}
\title{ReSurf-Endo: Relightable 2D Gaussian Splatting with 
Progressive Normal Refinement and Cross-Surfel Coupling for Endoscopy}
\author{
    Jiawei Zhang\textsuperscript{\rm 1},
    Xiaogang Du\textsuperscript{\rm 1}\corresponding,
    Tao Lei\textsuperscript{\rm 2,\rm 1},
    Tongfei Liu\textsuperscript{\rm 1},
    Yingbo Wang\textsuperscript{\rm 1}
}
\affiliations{
    \textsuperscript{\rm 1}Shaanxi Joint Laboratory of Artificial Intelligence and School of Electronic Information and Artificial Intelligence,\\
    Shaanxi University of Science and Technology\\
    \textsuperscript{\rm 2}College of Physics and Information Engineering, Fuzhou University\\
    hello.jiawei@outlook.com, \{duxiaogang, leitao, liutongfei, wangyingbo\}@sust.edu.cn
}
\begin{document}
\maketitle
\begin{abstract}
Relightable endoscopic reconstruction supports simulation, augmented-reality-assisted
intervention, and post-operative review. Near-field, camera-mounted illumination produces rapidly
varying specular highlights on wet tissue, coupling local appearance to surface orientation and
target-view visibility and making stable Bidirectional Reflectance Distribution Function (BRDF)
shading difficult. To address this issue, we propose a relightable 2D Gaussian
Splatting (2DGS) framework with progressive normal \textbf{Re}finement and cross-\textbf{Surf}el coupling for \textbf{Endo}scopy (\textbf{ReSurf-Endo}).
First, we employ 2DGS to provide explicit, view-consistent geometric
normals and surface-aligned rasterization, establishing a geometric basis for per-surfel BRDF
evaluation. Second, we design a
\textbf{F}requency-\textbf{P}rogressive \textbf{N}ormal \textbf{R}esidual \textbf{F}ield (\textbf{FPNRF}) that predicts bounded, view-conditioned
shading-normal corrections through low- and high-frequency residual branches. FPNRF models coarse
shading structure and progressively introduces high-frequency detail as surfel geometry stabilizes.
Third, we design \textbf{SurfelLink}, a cross-surfel coupling module that rasterizes per-surfel
features into a target-view screen-space map and resamples visible-surface evidence at each
surfel to condition diffuse shading. Experiments on C3VD and RotateColon demonstrate
that ReSurf-Endo achieves state-of-the-art quality for fixed-light reconstruction 
and coherent novel-view relighting under decoupled illumination.
\end{abstract}

\begin{links}
    \link{Code}{https://github.com/Jwei-Z/ReSurf-Endo}
\end{links}

\begin{figure*}[t]
\centering
\includegraphics[width=0.90\textwidth]{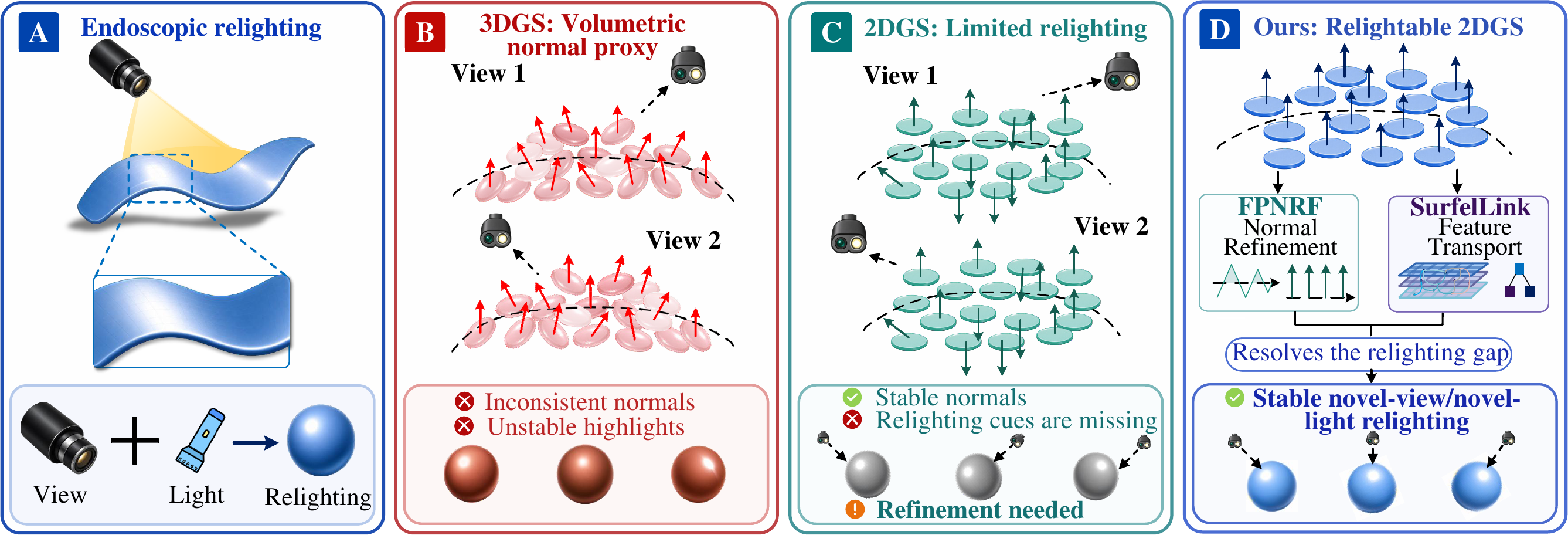}
\caption{Conceptual comparison of endoscopic relighting paradigms.
(A) Standard rendering with coupled near-field illumination and tissue appearance.
(B) 3DGS with proxy-normal volumetric splats.
(C) 2DGS with macro-normal oriented surfels.
(D) \ours{} improves 2DGS with normal refinement (FPNRF) and cross-surfel coupling (SurfelLink) for BRDF shading.}
\label{fig:motivation}
\end{figure*}
\section{Introduction}

Reconstructing the endoscopic scene is only the first step toward useful surgical visualization.
For simulation, augmented-reality-assisted intervention, and post-operative review, a reconstructed
lumen must also respond predictably when the camera or its illumination changes
~\cite{Bobrow2023,EndoNeRF,EndoSurf,PR-ENDO}. This requirement is particularly challenging in
endoscopy because the light source is near the camera and wet tissue produces strong,
view-dependent highlights. Under this near-field configuration, the observed intensity combines
local illumination, tissue reflectance, surface orientation, and target-view visibility
(See Figure~\ref{fig:motivation}(A)). A relightable representation must preserve geometric information
while providing a controlled appearance model for these coupled effects.

Recent endoscopic relighting methods have begun to incorporate explicit material and shading
models. For example, PR-ENDO~\cite{PR-ENDO} combines 3D Gaussian Splatting (3DGS)
~\cite{Kerbl2023} with a Cook-Torrance~\cite{CookTorrance1982} microfacet Bidirectional
Reflectance Distribution Function (BRDF), Schlick~\cite{Schlick1994}, and a
learned diffuse component. However, BRDF evaluation faces a geometric mismatch because a 3D
Gaussian is volumetric whereas the BRDF requires a surface-oriented normal. Its covariance-axis
normal proxy need not coincide with the normal of the visible alpha-composited surface, whose
projected footprint and visibility vary with the viewing ray~\cite{Huang2DGS}. The two normals can
therefore diverge after alpha compositing (See Figure~\ref{fig:motivation}(B)). This ambiguity can make
it difficult to attribute a highlight to stable surface orientation rather than to view-dependent
composition.

2D Gaussian Splatting (2DGS)~\cite{Huang2DGS} provides a natural starting point because it
represents the scene with oriented planar surfels whose tangent directions define an explicit
geometric normal (See Figure~\ref{fig:motivation}(C)). This surface-aligned representation provides a
direct geometric input for BRDF evaluation, extending the normal-aware use of 2DGS in
Endo-2DTAM~\cite{Endo-2DTAM} from tracking to appearance modeling. However, 2DGS alone does
not resolve two remaining challenges: a macro-scale surfel normal may not explain the
high-frequency shading seen on wet tissue, and independent surfel shading has no channel for
incorporating context from other visible surfels.

To address these issues, we propose a relightable 2DGS framework with progressive normal \textbf{Re}finement and cross-\textbf{Surf}el coupling for \textbf{Endo}scopy, namely \textbf{ReSurf-Endo}.
ReSurf-Endo uses 2DGS surfels as the geometric component of the BRDF model and pairs them with
two appearance modules (See Figure~\ref{fig:motivation}(D)). The Frequency-Progressive Normal Residual
Field (FPNRF) produces bounded, view-conditioned shading-normal corrections. Its low-frequency and progressive 
high-frequency branches let the shading correction develop alongside surfel geometry.
We further design \textbf{SurfelLink} to rasterize compact per-surfel features into a target-view map and
resample visible-surface context at each surfel before diffuse shading. Together, these components
separate explicit geometric orientation, bounded shading correction, and rasterization-based
cross-surfel context.

Our contributions can be summarized as follows:

\begin{itemize}
\item We propose \textbf{2DGS-BRDF Surfels}, a representation that exposes view-consistent 2DGS
  surfel normals as explicit per-surfel BRDF geometry and establishes a geometric foundation for
  relightable endoscopic reconstruction.
\item We design \textbf{FPNRF}, a normal-refinement module that preserves explicit surfel geometry 
while learning bounded, view-conditioned dual-frequency residuals, progressively releasing high-frequency 
shading as geometry stabilizes.
\item We design \textbf{SurfelLink}, a lightweight rasterization-native module establishing 
projective coupling among visible surfels via feature rasterization and resampling, 
incorporating local surface context to condition diffuse shading.
\item We evaluate \textbf{ReSurf-Endo} on C3VD and RotateColon, achieving state-of-the-art fixed-light
  novel-view reconstruction and visually demonstrating coherent source-decoupled relighting under
  matched illumination.
\end{itemize}

\begin{figure*}[t]
\centering
\includegraphics[width=0.95\textwidth]{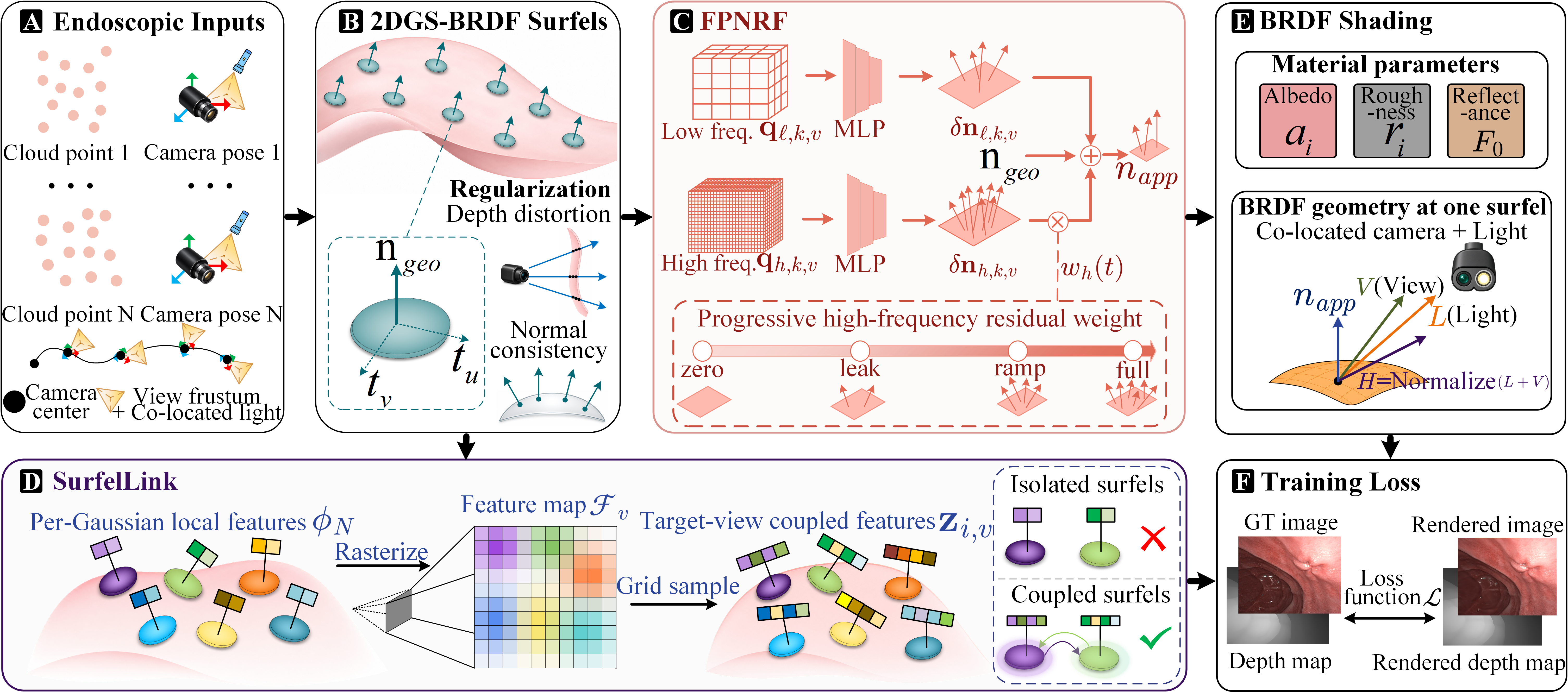}
\caption{Overview of \ours{}. An initial point cloud and camera poses are
used to initialize oriented 2D Gaussian surfels with geometry, material parameters, and learnable features.
FPNRF converts the geometric surfel normal into a bounded appearance normal, while SurfelLink
couples features among overlapping visible surfels. These attributes drive near-field BRDF shading,
and the rendered color and depth maps are supervised against the reference image and depth map.}
\label{fig:framework}
\end{figure*}

\section{Related Work}

\subsection{Radiance-Field Reconstruction}
Neural Radiance Fields (NeRF) introduced continuous volumetric radiance fields for view synthesis~\cite{Mildenhall2020NeRF}.
Subsequent work improved sampling, scalability, and factorization~\cite{Barron2021MipNeRF,Muller2022InstantNGP,Chen2022TensoRF}, while geometry-oriented methods coupled rendering losses with surface reconstruction~\cite{Yariv2020IDR,Wang2021NeuS}.
3DGS introduced rasterized Gaussian primitives for efficient scene representation~\cite{Kerbl2023}; 2DGS subsequently represented them as oriented planar disks with explicit surfel geometry~\cite{Huang2DGS}.

\subsection{Dynamic and Endoscopic Neural Representations}
Dynamic neural rendering extends scene representations with deformation fields or higher-dimensional
representations~\cite{Pumarola2021DNeRF,Park2021Nerfies,Park2021HyperNeRF,Wu20234DGS,Yang2023Deformable3DGS}.
Endoscopic reconstruction systems apply these ideas to deformable reconstruction, tracking, and mapping~\cite{EndoNeRF,EndoSurf,EndoGSLAM,EndoGaussian,Endo-4DGS}.
These studies address endoscopic geometry and motion. However, our work focuses on BRDF-aware appearance modeling for fixed-light sequences under near-field, camera-mounted illumination.

\subsection{Endoscopic Gaussian Inverse Relighting}
Endoscopic Gaussian relighting combines rasterization with explicit material 
and shading models. PR-ENDO~\cite{PR-ENDO} integrates physically based 
relighting and tissue regularization into 3DGS. SuGaR~\cite{SuGaR} binds Gaussians to meshes and 2DGS~\cite{Huang2DGS} offers explicit surfel geometry, while Endo-2DTAM uses 2DGS normals for tracking~\cite{Endo-2DTAM}. However, a macro-scale surfel normal alone 
cannot capture broad shading and view-dependent specular detail. 
To bridge this gap, FPNRF preserves underlying geometric normals while progressively learning view corrections.

More broadly, neural inverse rendering factorizes shape, reflectance, and
illumination or shading~\cite{NeRV,PhySG,NeRFactor,TensoIR,Verbin2022RefNeRF}; Gaussian-based
methods add learned shading, ray-traced visibility, and complex light transport~\cite{GS-IR,GaussianShader,Relightable3DGaussian,SVG-IR,IRGS,GIGS}.
Endoscopic imaging instead uses a near-field, co-located source, producing inverse-square falloff and
view-dependent highlights on wet mucosa. ReSurf-Endo targets this setting with 2DGS 
normals, BRDF shading, and rasterized cross-surfel coupling.
\section{Method}\label{sec:method}

We formulate relightable endoscopic reconstruction as joint optimization of surfel geometry,
material parameters, learned per-surfel features, and neural shading functions. Figure~\ref{fig:framework} depicts the overall ReSurf-Endo pipeline. EndoGSLAM~\cite{EndoGSLAM} provides the initial
point cloud and camera poses in Figure~\ref{fig:framework}(A), which are used to initialize the oriented 2DGS surfels
in Figure~\ref{fig:framework}(B), establishing a shared surface state comprising geometry, material
attributes, and compact features. This state is then refined along two complementary paths:
FPNRF in Figure~\ref{fig:framework}(C) maps the stable geometric normal to a bounded shading normal, whereas
SurfelLink in Figure~\ref{fig:framework}(D) establishes target-view cross-surfel coupling among visible surfels. Figure~\ref{fig:framework}(E)
brings these complementary attributes together with the near-field illumination for BRDF shading,
and rasterizes the shaded surfels into color and depth maps. Figure~\ref{fig:framework}(F) supervises these renderings
with the training image and reference depth map. For $N$ 2D Gaussian surfels and
training views $\mathcal{V}_{\mathrm{tr}}$, we write the complete training problem compactly as
\begin{equation}
\Theta^{\star}=\arg\min_{\Theta}
\sum_{v\in\mathcal{V}_{\mathrm{tr}}}
\mathcal{L}_v(\Theta),
\label{eq:problem}
\end{equation}
where $\mathcal{L}_v$ denotes the full per-view objective, whose reconstruction and
regularization terms are specified in the Training Loss subsection. The parameter
set $\Theta$ contains, for each surfel $i$, its center $\mathbf{p}_i$, orientation $\mathbf{R}_i$, scale
$\mathbf{s}_i$, opacity $o_i$, material attributes comprising per-surfel RGB albedo $\mathbf{a}_i$, roughness $r_i$, and Fresnel reflectance $F_{0,i}$, and compact
feature $\boldsymbol{\phi}_i$, together with the network weights $\psi$.

The orientation $\mathbf{R}_i$ supplies a stable geometric surfel normal, FPNRF maps that normal to an appearance normal for BRDF
evaluation, and SurfelLink provides a target-view feature vector before diffuse shading. We distinguish these
roles throughout: $\mathbf{n}_{\mathrm{geo},i}$ is the geometric 2DGS normal, whereas
$\mathbf{n}_{\mathrm{app},i,v}$ is a bounded shading normal used by the BRDF.

\subsection{2DGS-BRDF Surfels}\label{sec:preliminaries}

2DGS~\cite{Huang2DGS} represents a 3D scene as oriented Gaussian
disks. Each surfel has a
center $\mathbf{p}_i$, tangential directions $\mathbf{t}_{u,i},\mathbf{t}_{v,i}$, and
scales. Its geometric normal is explicit:
\begin{equation}
\mathbf{n}_{\mathrm{geo},i}
=\mathbf{R}_i\mathbf{e}_3
=\frac{\mathbf{t}_{u,i}\times\mathbf{t}_{v,i}}
{\|\mathbf{t}_{u,i}\times\mathbf{t}_{v,i}\|_2},
\label{eq:surfel-normal}
\end{equation}
where $\mathbf{R}_i$ is the surfel orientation and $\mathbf{e}_3$ is the third canonical basis vector in
the local surfel frame.
We adopt 2DGS for BRDF-aware endoscopic relighting due to three key properties:
(1)~\textbf{Explicit per-surfel geometric normal:} Each 2DGS surfel has a well-defined
  normal fixed in the surfel frame. Every ray-splat intersection lies on its
  supporting plane, independent of the viewing ray. This normal provides the geometric reference
  for microfacet BRDF evaluation.
(2)~\textbf{Surface-aligned disks:} 2D scaling keeps children in the
  parent's tangent plane during densification. The resulting discrete surface representation
  matches thin mucosal structure.
(3)~\textbf{Rasterization-native surfel geometry:} The 2DGS rasterizer exposes
  surface-aligned surfels and per-surfel normals while preserving efficient splatting. This enables joint BRDF shading and SurfelLink feature rasterization.

\begin{figure*}[t]
\centering
\includegraphics[width=0.95\textwidth]{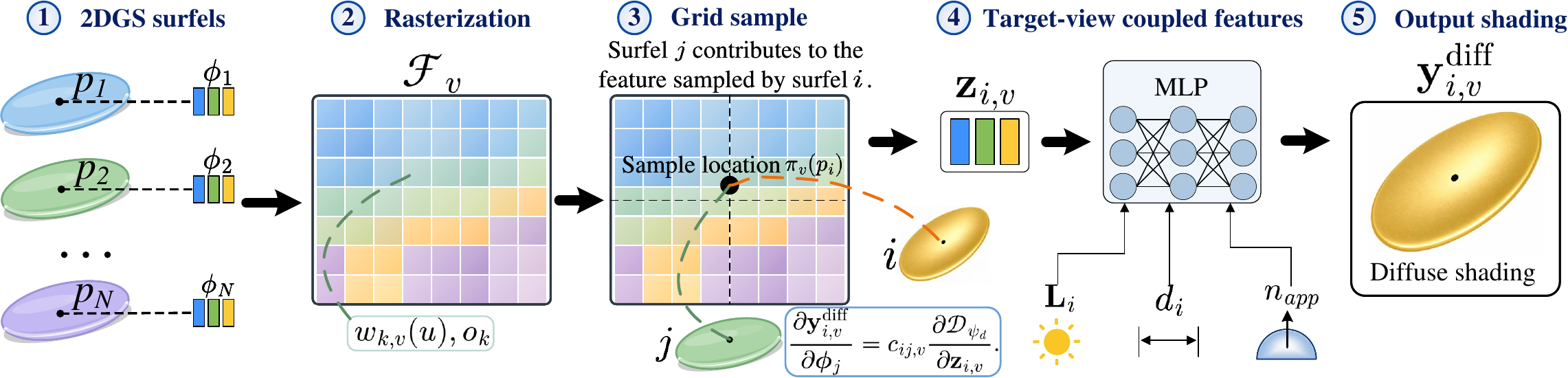}
\caption{SurfelLink mechanism. The module performs rasterization-based cross-surfel
coupling by rasterizing learned per-surfel features to a screen-space map and sampling the
composited map at projected surfel centers via the native splatting pipeline.}
\label{fig:modules}
\end{figure*}

\subsection{Frequency-Progressive Normal Residual Field}\label{sec:fpnrf}

Endoscopic imagery combines broad tissue geometry, spatially varying reflectance, and
view-dependent wet-surface highlights. FPNRF provides a compact shading-normal refinement
adapting BRDF shading to these appearance variations. It uses low- and high-frequency residual
branches to determine the view-conditioned appearance normal $\mathbf{n}_{\mathrm{app},i,v}$. During densification,
2DGS updates surfel support and projected footprints. Accordingly, the high-frequency residual is introduced progressively, 
with the low-frequency branch initially capturing coarse shading while subsequent 
stages incorporate specular details as surfel geometry stabilizes.

FPNRF defines $\mathbf{n}_{\mathrm{app},i,v}$ as a bounded,
view-conditioned shading-normal correction to the 2DGS surfel orientation $\mathbf{n}_{\mathrm{geo},i}$.
Low- and high-frequency residual branches use different positional-encoding bandwidths. Their inputs are
\begin{equation}
\left\{
\begin{aligned}
\mathbf{q}_{\ell,i,v}
 &=\big(\gamma_{\rho_\ell}(\mathbf{p}_i),
\mathbf{n}_{\mathrm{geo},i},\mathbf{V}_{i,v}\big),\\
\mathbf{q}_{h,i,v}
 &=\big(\gamma_{\rho_h}(\mathbf{p}_i),
\mathbf{n}_{\mathrm{geo},i},\mathbf{V}_{i,v}\big),
\end{aligned}
\right.
\label{eq:fpnrf-input}
\end{equation}
where $\gamma_{\rho}(\cdot)$ is a sinusoidal positional encoding with $\rho$ frequency bands.
The parameters $\rho_\ell$ and $\rho_h$ specify the band counts for the low- and high-frequency
branches, respectively, and $\mathbf{V}_{i,v}$ is the unit direction from surfel $i$ to the
camera of training view $v$.
The low-frequency branch captures coarse shading, while the high-frequency branch
targets view-dependent specular detail. Together, the two branches provide a compact BRDF
appearance model for coarse and fine shading variation. The two residual branches are
\begin{equation}
\left\{
\begin{aligned}
\delta\mathbf{n}_{\ell,i,v}
 &=\epsilon_\ell\tanh\!\left(g_{\ell}(\mathbf{q}_{\ell,i,v})\right),\\
\delta\mathbf{n}_{h,i,v}
 &=\epsilon_h\tanh\!\left(g_h(\mathbf{q}_{h,i,v})\right),
\end{aligned}
\right.
\label{eq:fpnrf-residual}
\end{equation}
where $g_\ell$ and $g_h$ are the low- and high-frequency MLPs, while $\epsilon_\ell$ and $\epsilon_h$
bound their residual outputs before normalization. At iteration $t$, the two residual branches
are combined as
\begin{equation}
\delta\mathbf{n}_{i,v}(t)
=\delta\mathbf{n}_{\ell,i,v}+w_h(t)\delta\mathbf{n}_{h,i,v},
\label{eq:fpnrf-combined-residual}
\end{equation}
where $w_h(t)\in[0,1]$ controls the contribution of the high-frequency residual at training
iteration $t$. The high-frequency residual weight follows a four-stage progressive schedule:
\begin{equation}
w_h(t)=
\begin{cases}
0, & t<K_s\\
w_{\mathrm{floor}}+(w_{\mathrm{ceil}}-w_{\mathrm{floor}})s,
& K_s\le t<K_1\\
w_{\mathrm{ceil}}+(1-w_{\mathrm{ceil}})h(\tau), & K_1\le t<K_2\\
1, & t\ge K_2
\end{cases}
\label{eq:fpnrf-schedule}
\end{equation}
where $K_s$, $K_1$, and $K_2$ are the schedule transition iterations,
$w_{\mathrm{floor}}$ and $w_{\mathrm{ceil}}$ are intermediate high-frequency weights,
$s=(t-K_s)/(K_1-K_s)$, $\tau=(t-K_1)/(K_2-K_1)$, and $h(x)=x^2(3-2x)$.
The BRDF normal is therefore
\begin{equation}
\mathbf{n}_{\mathrm{app},i,v}(t)=
\operatorname{normalize}\big(\mathbf{n}_{\mathrm{geo},i}
+\delta\mathbf{n}_{i,v}(t)\big),
\label{eq:appearance-normal}
\end{equation}
where $\operatorname{normalize}(\cdot)$ maps a nonzero vector to unit length. This normal
supplies the shading normal for Cook-Torrance evaluation. The 2DGS geometric normal
continues to define surfel orientation, and FPNRF supplies a bounded,
view-conditioned normal for BRDF evaluation.

\subsection{SurfelLink: Rasterization-Based Cross-Surfel Coupling}\label{sec:surfel-link}

Local shading evidence in endoscopic imagery is shared across nearby visible surfels. Folds,
specular highlights, and partially overlapping projected surfels induce correlated appearance
variation across the local surfel neighborhood. SurfelLink provides a lightweight,
rasterization-native cross-surfel coupling mechanism for these correlations. It rasterizes learned
surfel features into the target view and resamples the resulting feature map at each BRDF
evaluation point, thereby creating explicit projective links among visible surfels via the image-formation projection pipeline.

As shown in Figure~\ref{fig:modules}, SurfelLink constructs a normalized target-view feature map
\begin{equation}
\mathcal{F}_v(u)=
\frac{\sum_{i=1}^{N}\omega_{i,v}(u)\boldsymbol{\phi}_i}
{\sum_{i=1}^{N}\omega_{i,v}(u)+\varepsilon},
\label{eq:feature-map}
\end{equation}
where $\boldsymbol{\phi}_i\in\mathbb{R}^{d_\phi}$ is the learned feature of surfel $i$.
The nonnegative weight $\omega_{i,v}(u)$ accounts for opacity and depth-ordered transmittance,
while the positive constant $\varepsilon$ stabilizes normalization at low opacity.
The map contains an alpha-composited mixture of visible
surfels in the projected neighborhood. For surfel $i$, bilinear sampling
 at its projected center yields the target-view coupled feature:
\begin{equation}
\mathbf{z}_{i,v}
=\operatorname{bilinear}\big(\mathcal{F}_v,\pi_v(\mathbf{p}_i)\big),
\label{eq:surfel-link-sample}
\end{equation}
where $\pi_v$ is the target-view projection and $\operatorname{bilinear}(\cdot)$ denotes
bilinear sampling. Operationally, SurfelLink introduces minimal computational overhead, requiring only one $d_\phi$-channel 
feature-rasterization pass and one bilinear sample per surfel within the native splatting 
execution model. Both $\mathcal{F}_v$ and $\mathbf{z}_{i,v}$ are recomputed per
view. The resulting $\mathbf{z}_{i,v}$ is a target-view SurfelLink feature vector that summarizes
the visible projected neighborhood of surfel $i$. SurfelLink conditions diffuse shading through a compact MLP:
\begin{equation}
\begin{aligned}
\mathbf{y}^{\mathrm{diff}}_{i,v} = \mathcal{D}_{\psi_d}\big(
&\mathbf{a}_i, d_{i,v}, \mathbf{n}_{\mathrm{app},i,v}, \\
&\mathbf{L}_{i,v}, \mathbf{n}_{\mathrm{app},i,v}\!\cdot\!\mathbf{L}_{i,v}, \mathbf{z}_{i,v}\big),
\end{aligned}
\label{eq:diffuse-mlp}
\end{equation}
where $\mathcal{D}_{\psi_d}$ is the diffuse MLP with parameters $\psi_d$,
$\mathbf{y}^{\mathrm{diff}}_{i,v}\in\mathbb{R}^{3}$ is its diffuse modulation,
$\mathbf{a}_i$ is the per-surfel RGB albedo, $d_{i,v}$ is the normalized light-to-surfel distance, and
$\mathbf{L}_{i,v}$ is the unit direction toward the camera-mounted light source.

The rasterization-and-resampling sequence also creates direct feature coupling between surfels:
\begin{equation}
\frac{\partial \mathbf{y}^{\mathrm{diff}}_{i,v}}
{\partial \boldsymbol{\phi}_j}
=c_{ij,v}\frac{\partial \mathcal{D}_{\psi_d}}{\partial \mathbf{z}_{i,v}},
\label{eq:cross-surfel}
\end{equation}
where $c_{ij,v}$ is the alpha-compositing and bilinear-sampling coefficient through
which surfel $j\ne i$ contributes to the feature vector of surfel $i$ in view $v$.
An active contribution ($c_{ij,v}>0$) creates a direct coupling path
through the diffuse MLP given a non-zero local Jacobian with respect
to $\mathbf{z}_{i,v}$. More details are provided in the supplementary material.

\subsection{BRDF Shading}\label{sec:brdf-shading}
As summarized in Figure~\ref{fig:framework}(E), FPNRF supplies the appearance normal for
Cook--Torrance evaluation. Inspired by the endoscopic formulation of PR-ENDO~\cite{PR-ENDO}, 
we combine these complementary quantities
with the near-field illumination and material parameters. The height-correlated Smith visibility term~\cite{Heitz2014} is
\begin{equation}
V_{\mathrm{Smith},i,v}
=\left[
\begin{aligned}
&4(\mathbf{n}_{\mathrm{app},i,v}\!\cdot\!\mathbf{L}_{i,v})
(\mathbf{n}_{\mathrm{app},i,v}\!\cdot\!\mathbf{V}_{i,v})\\
&\times\big(1+\Lambda(\mathbf{L}_{i,v})+\Lambda(\mathbf{V}_{i,v})\big)
\end{aligned}
\right]^{-1},
\label{eq:smith-visibility}
\end{equation}
where $\mathbf{V}_{i,v}$ is the unit direction toward the camera,
$\Lambda(\mathbf{m})=(\sqrt{1+\alpha_{r,i}^2\tan^2\theta_{\mathbf{m}}}-1)/2$,
$\mathbf{m}\in\{\mathbf{L}_{i,v},\mathbf{V}_{i,v}\}$,
$\cos\theta_{\mathbf{m}}=\mathbf{n}_{\mathrm{app},i,v}\!\cdot\!\mathbf{m}$, and
$\alpha_{r,i}$ is the slope
parameter derived from roughness, and $\alpha_{r,i}=r_i^2$. Eq.~\ref{eq:smith-visibility} is evaluated for front-facing configurations,
with $\mathbf{n}_{\mathrm{app},i,v}\!\cdot\!\mathbf{L}_{i,v}>0$ and
$\mathbf{n}_{\mathrm{app},i,v}\!\cdot\!\mathbf{V}_{i,v}>0$.
The corresponding specular BRDF factor is
\begin{equation}
f_{s,i,v}=D_{i,v}F_{i,v}V_{\mathrm{Smith},i,v},
\label{eq:specular-factor}
\end{equation}
where $D_{i,v}$ is the GGX microfacet normal-distribution
function, and $F_{i,v}$ is Schlick's Fresnel factor evaluated from $F_{0,i}$.
The final linear shaded color is formulated as
\begin{equation}
\begin{aligned}
\mathbf{c}_{i,v} &= E_{i,v}(\mathbf{n}_{\mathrm{app},i,v}\cdot\mathbf{L}_{i,v}) \\
&\quad \times \left[ (\mathbf{1}-F_{i,v}) \odot \frac{\mathbf{a}_i \odot \mathbf{y}^{\mathrm{diff}}_{i,v}}{\pi} + f_{s,i,v}\mathbf{1} \right],
\end{aligned}
\label{eq:brdf-radiance}
\end{equation}
where $E_{i,v}=s_{\mathrm{src}} / (1+\kappa d_{i,v}^{p})$ represents the
near-field incident irradiance governed by learnable global 
attenuation parameters: source intensity $s_{\mathrm{src}}$, 
coefficient $\kappa$, and exponent $p$. The vector 
$\mathbf{1}\in\mathbb{R}^{3}$ is the unit RGB vector, 
$\mathbf{c}_{i,v}\in\mathbb{R}^{3}$ is the shaded color
assigned to surfel $i$ in view $v$, and $\odot$ denotes
element-wise multiplication. For non-front-facing configurations, 
the shaded color $\mathbf{c}_{i,v}$ evaluates to zero.
The 2DGS rasterizer subsequently projects and alpha-composites all shaded surfels to render the final image,
\begin{equation}
\hat{I}_v=\mathcal{R}_v\!\left(
\left\{\mathbf{p}_i,\mathbf{R}_i,\mathbf{s}_i,o_i,\mathbf{c}_{i,v}\right\}_{i=1}^{N}
\right),
\label{eq:shaded-rasterization}
\end{equation}
where $\mathcal{R}_v$ denotes the native 2DGS rasterizer for view $v$. This rendered image $\hat{I}_v$ is
used in the objective of Eq.~\ref{eq:problem}.

\subsection{Training Loss}\label{sec:implementation}

The total loss combines FPNRF and material regularization with photometric reconstruction and
the standard depth, distortion, and normal-consistency regularizers:
\begin{equation}
\begin{aligned}
\mathcal{L}_v
&=\lambda_{\mathrm{n}}\mathcal{L}_{\mathrm{nres}}
+\mathcal{L}_{\mathrm{mat}}
+\mathcal{L}_{\mathrm{rgb}}
+\lambda_{\mathrm{d}}\mathcal{L}_{\mathrm{depth}}\\
&\quad +\lambda_{\mathrm{dist}}\mathcal{L}_{\mathrm{dist}}
+\lambda_{\mathrm{nc}}\mathcal{L}_{\mathrm{nc}},
\end{aligned}
\label{eq:loss}
\end{equation}
where $\lambda_{\mathrm{n}}$, $\lambda_{\mathrm{d}}$, $\lambda_{\mathrm{dist}}$, and $\lambda_{\mathrm{nc}}$ weight
the FPNRF, depth, distortion, and normal-consistency terms, respectively.

The normal-residual regularizer constrains the low-frequency and high-frequency normal residuals:
\begin{equation}
\mathcal{L}_{\mathrm{nres}}
=\frac{1}{N}\sum_{i=1}^{N}\left(\|\delta\mathbf{n}_{\ell,i,v}\|_2^2
+w_h(t)\|\delta\mathbf{n}_{h,i,v}\|_2^2\right),
\label{eq:normal-reg}
\end{equation}
where $w_h(t)$ matches the progressive schedule defined in Eq.~\ref{eq:fpnrf-schedule}. The material regularizer is
\begin{equation}
\mathcal{L}_{\mathrm{mat}}
=\lambda_{\mathrm{a}}\mathcal{L}_{\mathrm{a}}
+\lambda_{\mathrm{r}}\mathcal{L}_{\mathrm{r}}
+\lambda_{\mathrm{F}}\mathcal{L}_{\mathrm{F}_0},
\label{eq:material-reg}
\end{equation}
where $\mathcal{L}_{\mathrm{a}}$, $\mathcal{L}_{\mathrm{r}}$, and
$\mathcal{L}_{\mathrm{F}_0}$ regularize albedo, roughness,
and Fresnel reflectance, respectively, and $\lambda_{\mathrm{a}}$, $\lambda_{\mathrm{r}}$, and
$\lambda_{\mathrm{F}}$ weight the three terms. The photometric term $\mathcal{L}_{\mathrm{rgb}}$ follows the standard 3DGS objective~\cite{Kerbl2023}.
The supervised depth term $\mathcal{L}_{\mathrm{depth}}$ follows the depth-loss formulation of
Gaussian Pancakes~\cite{GaussianPancakes}. The distortion and normal-consistency terms
$\mathcal{L}_{\mathrm{dist}}$ and $\mathcal{L}_{\mathrm{nc}}$ adopt the corresponding 2DGS formulations~\cite{Huang2DGS}. All terms are evaluated
for the sampled training view $v$. The supplementary material provides
Algorithm~\ref{alg:relightable-2dgs}.

\section{Experiments}\label{sec:experiments}
\subsection{Implementation Details}

\begin{table*}[t]
\centering

\small
\setlength{\tabcolsep}{4pt}
\begin{tabular}{@{}lcccccccc@{}}
\toprule
\multirow[c]{2}{*}{Method} & \multicolumn{3}{c}{C3VD} & \multicolumn{3}{c}{RotateColon} & \multicolumn{2}{c}{Efficiency} \\
\cmidrule(lr){2-4} \cmidrule(lr){5-7} \cmidrule(l){8-9}
& PSNR $\uparrow$ & SSIM $\uparrow$ & LPIPS $\downarrow$ & PSNR $\uparrow$ & SSIM $\uparrow$ & LPIPS $\downarrow$ & Training time (h) $\downarrow$ & FPS $\uparrow$ \\
\midrule
3DGS~\cite{Kerbl2023}   & 33.72 & 0.884 & \textbf{0.283} & 20.97 & \textbf{0.878} & 0.271 & $\approx$\textbf{0.25} & \textbf{163.24 $\pm$ 23.17} \\
2DGS~\cite{Huang2DGS}   & 32.76 & 0.858 & 0.308          & 18.66 & 0.826          & 0.431 & $\approx$0.4  & 127.62 $\pm$ 16.17 \\
PR-ENDO~\cite{PR-ENDO} & 33.71 & 0.893 & 0.300          & 21.23 & 0.873          & 0.291 & $\approx$1.2  & 31.51 $\pm$ 5.73 \\
IRGS~\cite{IRGS}       & 30.51 & 0.841 & 0.338          & 20.52 & 0.849          & 0.304 & $\approx$2.0    & 1.07 $\pm$ 0.29 \\
SSD-GS~\cite{SSD-GS}   & 31.22 & 0.861 & 0.329          & 19.76 & 0.843          & 0.298 & $\approx$2.5  & 20.71 $\pm$ 8.40 \\
Ref-DGS~\cite{Ref-DGS} & 32.72 & 0.878 & 0.309          & 21.04 & 0.855          & 0.272 & $\approx$0.3  & 39.67 $\pm$ 10.43 \\
\textbf{\ours{} (Ours)}       & \textbf{34.54} & \textbf{0.898} & 0.296 & \textbf{22.84} & 0.870 & \textbf{0.264} & $\approx$1.5  & 26.72 $\pm$ 6.46 \\
\bottomrule
\end{tabular}
\caption{Held-out novel-view reconstruction and efficiency on C3VD and RotateColon.
 Results on C3VD are averaged across ten sequences, while RotateColon features wider camera rotations.}
\label{tab:quantitative_comparison}
\end{table*}

\subsubsection{Datasets and Evaluation Protocol.}

We evaluate ReSurf-Endo on two endoscopic datasets: C3VD~\cite{Bobrow2023} and RotateColon~\cite{PR-ENDO}.
C3VD contains ten sequences spanning cecum, sigmoid, and transverse regions,
providing fixed-light observations alongside ground-truth depth maps. RotateColon 
evaluates novel-view synthesis under wider camera rotations. Across both datasets, 
we use held-out views for quantitative novel-view reconstruction and source-decoupled 
renders for qualitative novel-light variation.
We report Peak Signal-to-Noise Ratio (PSNR), Structural Similarity (SSIM), and Learned Perceptual Image Patch Similarity
(LPIPS) on fixed-light held-out views. C3VD results are averaged uniformly across its ten
sequences. We compare ReSurf-Endo against 3DGS, 2DGS, and recent Gaussian-based relighting methods.

\subsubsection{Training Configuration.}

We train \ours{} for 40,000 iterations on C3VD and 30,000 iterations on RotateColon using Adam. Each
FPNRF branch is a three-layer MLP with width 64 and uses $\rho_\ell=2$ and $\rho_h=6$
positional-encoding bands. SurfelLink uses a learned per-surfel feature of dimension $d_\phi=3$.
Complete training and optimization settings are provided in the supplementary material.

\subsection{Comparative Experiments}
\subsubsection{Novel-View Reconstruction Fidelity.}

To assess whether ReSurf-Endo preserves reconstruction fidelity, Table~\ref{tab:quantitative_comparison}
reports held-out novel-view results on C3VD and RotateColon. ReSurf-Endo
achieves the highest PSNR on both datasets, the highest SSIM on C3VD, and the lowest LPIPS on
RotateColon, while remaining competitive on the complementary metrics. Table~\ref{tab:quantitative_comparison}
also reports efficiency. Compared to relighting methods (PR-ENDO, IRGS, and SSD-GS), 
\ours{} trains in approximately 1.5 hours and renders at 26.72$\pm$6.46 FPS, achieving favorable training time
and rendering speed.

\begin{figure}[t]
\centering
\includegraphics[width=0.92\linewidth]{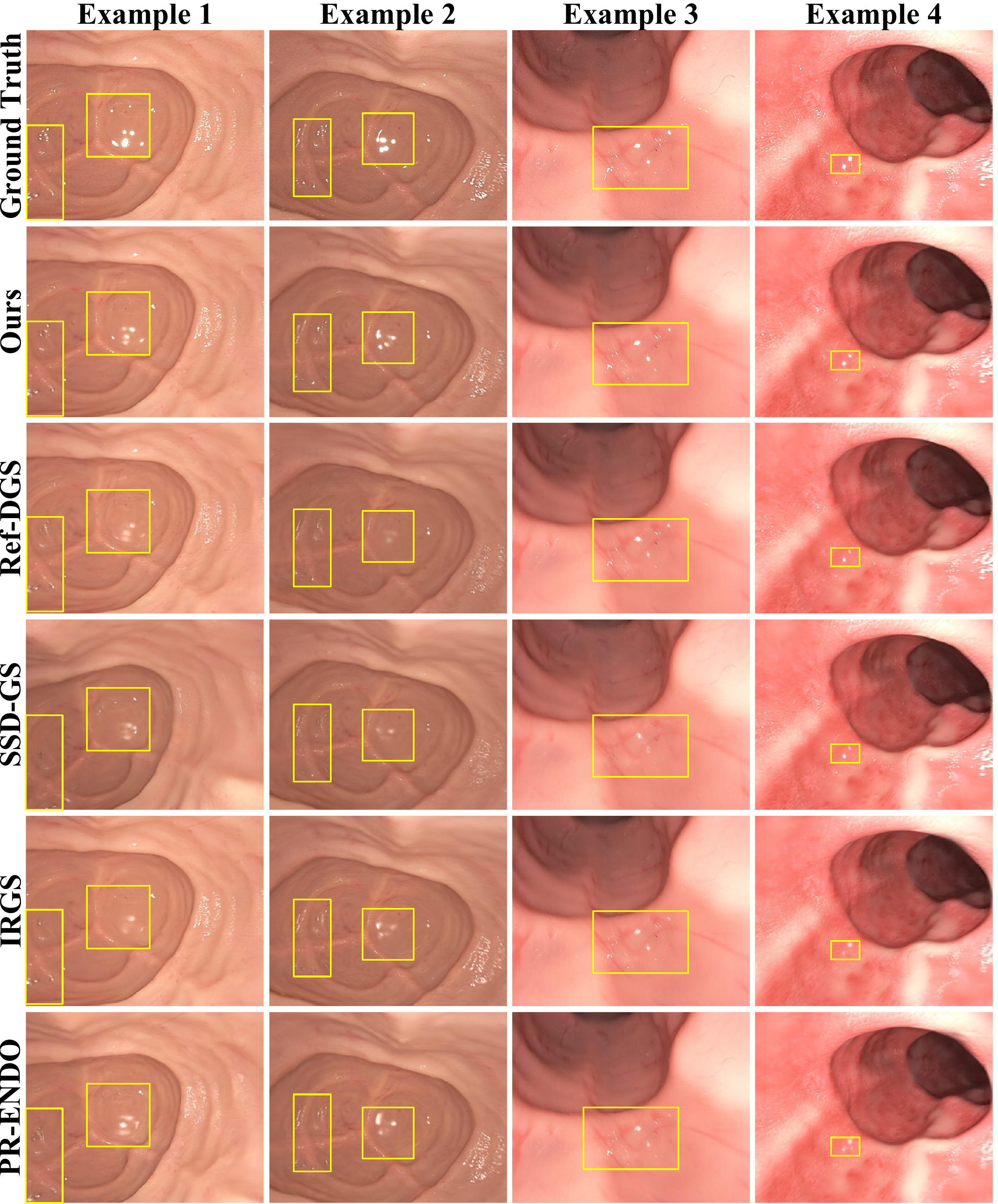}
\caption{Qualitative novel-view reconstruction on C3VD.}
\label{fig:qualitative-comparison}
\end{figure}

\begin{figure}[!t]
\centering
\includegraphics[width=0.92\columnwidth]{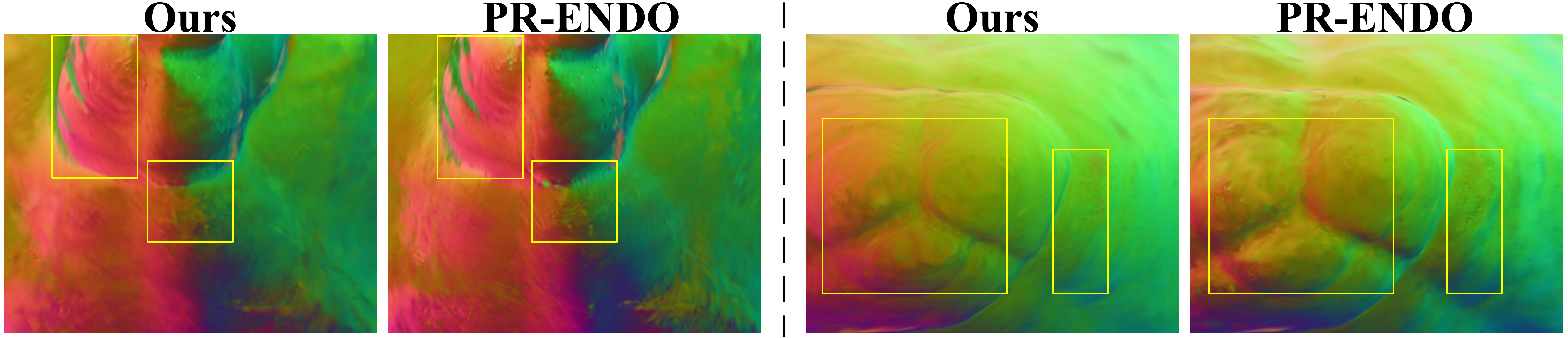}
\caption{Qualitative appearance-normal visualization on C3VD. Colors encode normal orientations.}
\label{fig:normal-comparison}
\end{figure}

\begin{figure}[htbp]
\centering
\includegraphics[width=0.91\columnwidth,keepaspectratio]{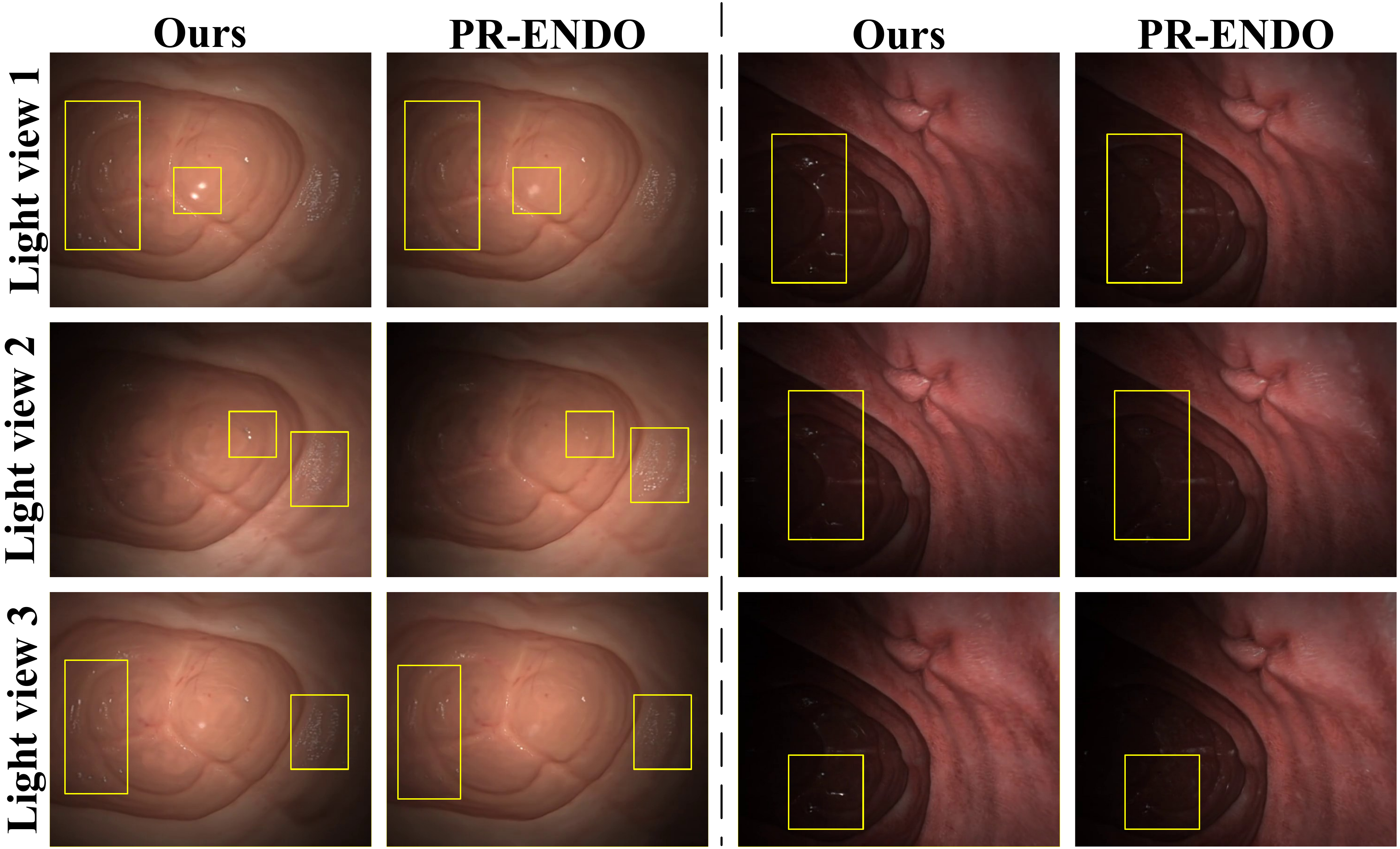}
\caption{Qualitative novel-light synthesis via source decoupling on C3VD.}
\label{fig:light-variation}
\end{figure}

\subsubsection{Qualitative Novel-View Reconstruction.}

To examine reconstruction quality beyond aggregate metrics, Figure~\ref{fig:qualitative-comparison} compares held-out C3VD views. ReSurf-Endo
preserves broad mucosal structure and local fold boundaries while reproducing highlight placement
more faithfully, particularly in darker lumen regions. These visual comparisons are consistent
with the quantitative trends in Table~\ref{tab:quantitative_comparison}. Figure~\ref{fig:normal-comparison} compares the appearance-normal fields of \ours{} and PR-ENDO
under the same visualization convention. ReSurf-Endo produces spatially coherent fields
over broad folds while retaining orientation changes near visible boundaries.

\subsubsection{Controlled Qualitative Novel-Light Variation.}

We decouple the light source from the camera at inference and compare \ours{} and PR-ENDO
under identical novel-light settings. For each rendered sequence, scene parameters remain
fixed and only the light setting changes. Figure~\ref{fig:light-variation}
illustrates spatially coherent light variation, with \ours{} preserving local tissue structure
and producing clearer, more consistent highlights than PR-ENDO under matched settings.

\subsubsection{Qualitative Appearance Allocation.}

\begin{figure}[t]
\centering
\includegraphics[width=0.95\columnwidth]{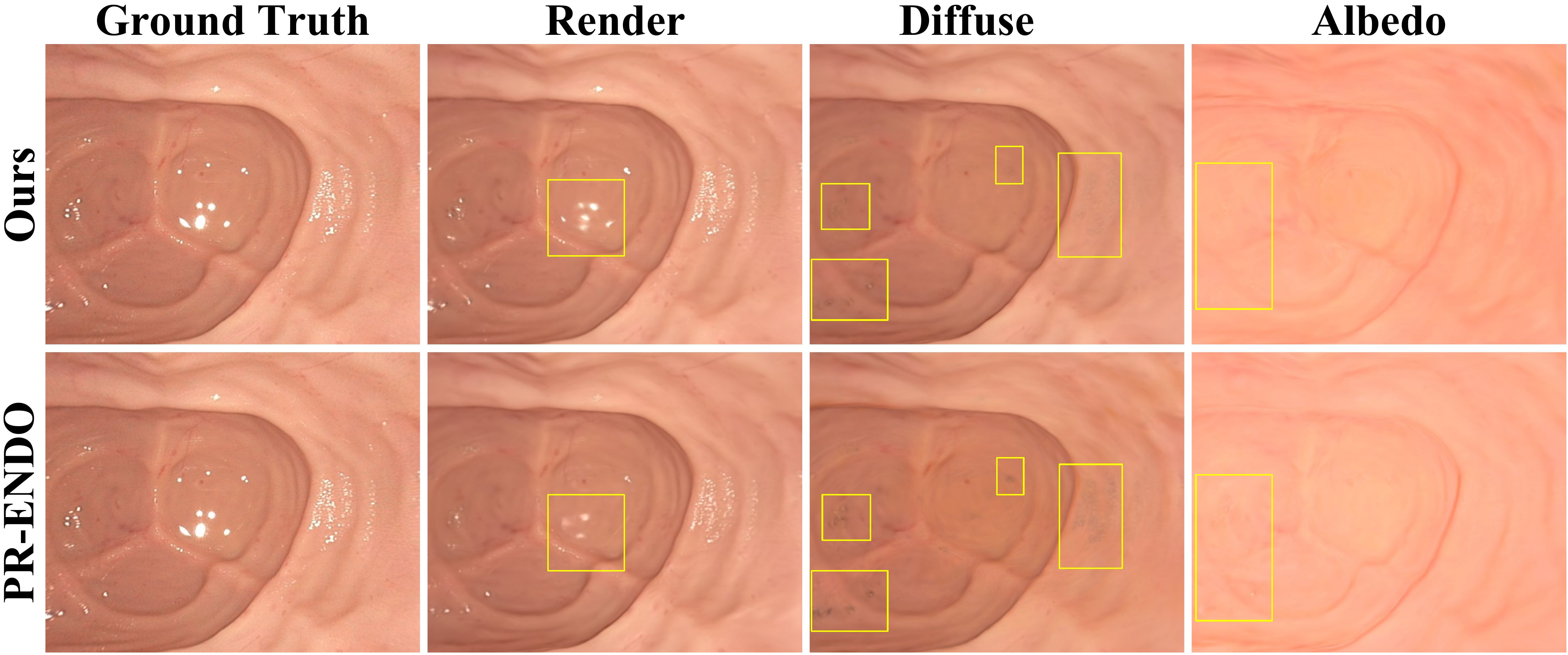}
\caption{Qualitative appearance decomposition under C3VD illumination.}
\label{fig:appearance-decomposition}
\end{figure}

Figure~\ref{fig:appearance-decomposition} visualizes the disentangled 
learned diffuse shading, albedo, and specular highlights. 
The albedo map generated by \ours{} is substantially cleaner, 
achieving better separation between the diffuse component and specular reflections.

\subsection{Ablation Studies}
\subsubsection{Component Ablation.}

To evaluate SurfelLink, FPNRF, and progressive release, we construct a 2DGS-BRDF baseline 
(the first row of Table~\ref{tab:ablation}) that shades 2DGS surfels directly via the 
near-field Cook--Torrance BRDF with geometric normals and unmodulated albedo, 
and activate each module sequentially.
Table~\ref{tab:ablation} reports the fixed-light reconstruction performance on C3VD and
RotateColon. SurfelLink alone improves the base representation, whereas coupling it with FPNRF
without progression degrades performance on both datasets. This interaction is consistent with
fully active high-frequency normal corrections competing with the learned diffuse pathway before
the geometry stabilizes. Progressive release regularizes joint optimization, and the
full combination yields the best PSNR, SSIM, and LPIPS on both datasets.

\begin{table}[t]
\centering
\small
\setlength{\tabcolsep}{0pt} 
\begin{tabular*}{\columnwidth}{@{\extracolsep{\fill}}ccccccccc@{}}
\toprule
\multirow{2}{*}{\shortstack{FPN\\RF}} & \multirow{2}{*}{Prog.} & \multirow{2}{*}{\shortstack{Surfel\\Link}} & \multicolumn{3}{c}{C3VD} & \multicolumn{3}{c}{RotateColon} \\
\cmidrule(lr){4-6} \cmidrule(l){7-9}
& & & PSNR$\uparrow$ & SSIM$\uparrow$ & LPIPS$\downarrow$ & PSNR$\uparrow$ & SSIM$\uparrow$ & LPIPS$\downarrow$ \\
\midrule
& & & 31.24 & 0.812 & 0.331 & 18.83 & 0.812 & 0.446 \\
& & \checkmark & 33.45 & 0.869 & 0.301 & 20.16 & 0.840 & 0.371 \\
\checkmark & & & 32.43 & 0.840 & 0.311 & 19.84 & 0.847 & 0.402 \\
\checkmark & & \checkmark & 31.14 & 0.845 & 0.344 & 18.22 & 0.833 & 0.467 \\
\checkmark & \checkmark & & 33.07 & 0.870 & 0.303 & 21.42 & 0.857 & 0.329 \\
\checkmark & \checkmark & \checkmark & \textbf{34.54} & \textbf{0.898} & \textbf{0.296} & \textbf{22.84} & \textbf{0.870} & \textbf{0.264} \\
\bottomrule
\end{tabular*}
\caption{Ablation study on held-out novel views.}
\label{tab:ablation}
\end{table}

\begin{figure}[t]
\centering
\includegraphics[width=0.94\columnwidth]{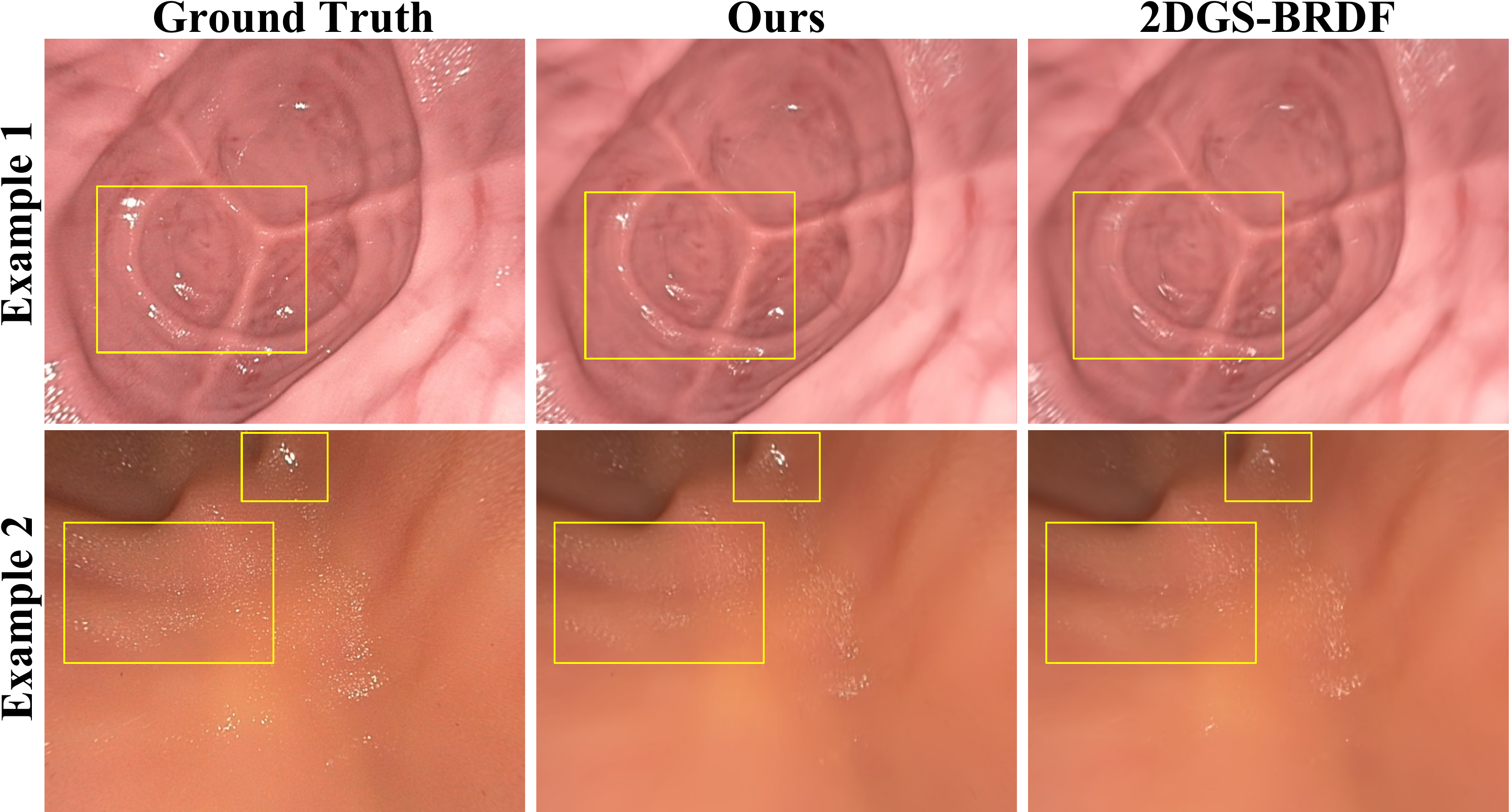}
\caption{Qualitative relighting comparison under C3VD illumination.}
\label{fig:base-lighting-comparison}
\end{figure}

Figure~\ref{fig:base-lighting-comparison} compares 2DGS-BRDF 
with \ours{} under C3VD illumination. Through joint FPNRF 
normal correction and SurfelLink diffuse modulation, 
\ours{} better preserves local intensity transitions and 
specular highlights.

\subsubsection{Loss Ablation.}

Table~\ref{tab:loss-ablation} evaluates the FPNRF and material regularization 
losses. Removing either regularizer degrades PSNR, SSIM, and LPIPS on both 
datasets, confirming both terms are essential for optimal rendering fidelity.

\begin{table}[!htbp]
\centering
\small
\setlength{\tabcolsep}{1.5pt}
\begin{tabular}{@{}lcccccc@{}}
\toprule
\multirow[c]{2}{*}{Method} & \multicolumn{3}{c}{C3VD} & \multicolumn{3}{c}{RotateColon} \\
\cmidrule(lr){2-4}\cmidrule(lr){5-7}
& PSNR $\uparrow$ & SSIM $\uparrow$ & LPIPS $\downarrow$ & PSNR $\uparrow$ & SSIM $\uparrow$ & LPIPS $\downarrow$ \\
\midrule
Full model   & \textbf{34.54} & \textbf{0.898} & \textbf{0.296} & \textbf{22.84} & \textbf{0.870} & \textbf{0.264} \\
w/o $\mathcal{L}_{\mathrm{nres}}$    & 33.97 & 0.884 & 0.308 & 22.06 & 0.865 & 0.279 \\
w/o $\mathcal{L}_{\mathrm{mat}}$ & 34.37 & 0.892 & 0.299 & 22.49 & 0.861 & 0.272 \\
\bottomrule
\end{tabular}
\caption{Ablation study of loss components.}
\label{tab:loss-ablation}
\end{table}

\begin{table}[t]
\centering
\small
\setlength{\tabcolsep}{0pt}
\begin{tabular*}{\columnwidth}{@{\extracolsep{\fill}}ccccccc@{}}
\toprule
\multirow{2}{*}{Parameter setting} & \multicolumn{3}{c}{C3VD} & \multicolumn{3}{c}{RotateColon} \\
\cmidrule(lr){2-4} \cmidrule(l){5-7}
& PSNR $\uparrow$ & SSIM $\uparrow$ & LPIPS $\downarrow$ & PSNR $\uparrow$ & SSIM $\uparrow$ & LPIPS $\downarrow$ \\
\midrule
$(\rho_\ell,\rho_h)=(1,4)$ & 34.47 & 0.895 & 0.298 & 22.57 & 0.864 & 0.269 \\
$(\rho_\ell,\rho_h)=(2,6)$ & \textbf{34.54} & \textbf{0.898} & \textbf{0.296} & \textbf{22.84} & \textbf{0.870} & \textbf{0.264} \\
$(\rho_\ell,\rho_h)=(3,8)$ & 34.27 & 0.891 & 0.301 & 22.38 & 0.859 & 0.274 \\
\midrule
$\lambda_{\mathrm{n}}=0.001$ & 33.72 & 0.880 & 0.312 & 22.17 & 0.852 & 0.282 \\
$\lambda_{\mathrm{n}}=0.01$ & \textbf{34.54} & \textbf{0.898} & \textbf{0.296} & \textbf{22.84} & \textbf{0.870} & \textbf{0.264} \\
$\lambda_{\mathrm{n}}=0.1$ & 34.07 & 0.886 & 0.306 & 22.02 & 0.846 & 0.286 \\
\midrule
$d_\phi=1$ & 33.52 & 0.875 & 0.318 & 21.67 & 0.835 & 0.296 \\
$d_\phi=3$ & \textbf{34.54} & \textbf{0.898} & \textbf{0.296} & \textbf{22.84} & \textbf{0.870} & \textbf{0.264} \\
$d_\phi=8$ & 31.29 & 0.832 & 0.362 & 22.71 & 0.867 & 0.266 \\
\bottomrule
\end{tabular*}
\caption{Sensitivity of hyperparameters.}
\label{tab:hparams}
\end{table}

\subsection{Discussion}\label{sec:limitations}

\subsubsection{Hyperparameter Sensitivity.}

We vary one hyperparameter at a time while keeping the remaining training
protocol fixed. Table~\ref{tab:hparams} evaluates FPNRF frequency split,
regularization strength, and SurfelLink feature dimension, respectively.
\ours{} achieves the optimal performance across all metrics on both 
C3VD and RotateColon when configured with $(\rho_\ell, \rho_h) = (2, 6)$, $\lambda_{\mathrm{n}} = 0.01$, 
and $d_\phi = 3$. Specifically, the frequency split $(\rho_\ell, \rho_h) = (2, 6)$ yields 
the highest reconstruction quality, outperforming alternative splits. Setting 
$\lambda_{\mathrm{n}} = 0.01$ delivers peak scores across all three evaluation metrics, 
whereas both larger and smaller values reduce performance. Similarly, a feature 
dimension of $d_\phi = 3$ provides the superior representation capability, 
with $d_\phi = 8$ exhibiting a noticeable degradation on C3VD.

\subsubsection{Scope.}
Our evaluation is conducted under a co-located camera-light setup with fixed-light 
C3VD observations, camera poses, and depth supervision. Within this scope, we evaluate 
the accuracy of BRDF appearance allocation alongside the visual quality of 
source-decoupled novel-light relighting.

\subsubsection{Limitations.}

SurfelLink operates on visible surfels in the target-view rasterization, and longer-range or
occluded interactions remain an extension direction. Evaluation on real clinical videos is an
important next step.

\section{Conclusion}

We propose ReSurf-Endo, a relightable 2DGS framework with
progressive normal refinement and cross-surfel coupling for endoscopy. 
By synergistically integrating explicit surfel geometry with FPNRF and 
SurfelLink, ReSurf-Endo harmonizes physical orientation and learned 
appearance representations for robust near-field BRDF shading. 
Extensive evaluations on C3VD and RotateColon 
demonstrate that \ours{} consistently achieves 
state-of-the-art performance on fixed-light novel-view 
reconstruction and exhibits coherent, photorealistic 
source-decoupled light variation.

\section*{Acknowledgments}
This work was supported in part by the National Natural Science Foundation of China (Program Nos.~62271296, 62601502, 62201334), in part by the Young Science and Technology Innovation Leading Talents Program of Xi'an, China (Program No.~25ZQRC00019), in part by the Innovation Capability Support Plan Project in Shaanxi Province (Program No.~2025RS-CXTD-012), and in part by the Natural Science Basic Research Program of Shaanxi (Program Nos.~2026JC-YBMS-0739, 2025JC-YBQN-800).

\FloatBarrier

\input{Supplementary2027}

\end{document}

%% file: Supplementary2027.tex
\appendix
\setcounter{equation}{0}
\renewcommand{\theequation}{A.\arabic{equation}}
\setcounter{figure}{0}
\renewcommand{\thefigure}{A.\arabic{figure}}
\setcounter{table}{0}
\renewcommand{\thetable}{A.\arabic{table}}
\setcounter{algorithm}{0}
\renewcommand{\thealgorithm}{A.\arabic{algorithm}}
\flushbottom

\twocolumn[{
\begin{center}
{\Large\bfseries Supplementary Material\par}
{\large\bfseries ReSurf-Endo: Relightable 2D Gaussian Splatting with Progressive Normal Refinement\\
and Cross-Surfel Coupling for Endoscopy\par}
\end{center}
\vspace{0.5em}
}]

\section{Additional Methodological Details}

Throughout this supplement, $i$ and $j$ index surfels, $v$ indexes a camera view,
$u\in\mathbb{R}^{2}$ denotes an image-plane location, and $N$ is the number of
surfels. Bold lowercase symbols denote vectors, bold uppercase symbols denote
matrices. The notation $\|\cdot\|_2$ denotes the Euclidean norm for vectors and
the spectral norm for matrices, while $\|\cdot\|_\infty$ denotes the maximum
norm.

\subsection{2DGS-BRDF Surfels}

\paragraph{Geometric distinction from volumetric Gaussian proxies.}
This note clarifies the distinction between the fixed world-space covariance axis
of an individual volumetric Gaussian and the view-dependent field obtained after
projection and compositing. Let $\mathbf{s}_i\in\mathbb{R}^{3}$ be the Gaussian
scale vector, $\mathbf{R}_i\in\mathbb{R}^{3\times3}$ its rotation matrix,
$\mathbf{S}_i=\operatorname{diag}(\mathbf{s}_i)$ the corresponding diagonal scale
matrix, and $\mathbf{e}_{\mathrm{min},i}$ the canonical axis associated with the
unique smallest component of $\mathbf{s}_i$. After fixing a consistent sign for
this axis, the covariance $\mathbf{\Sigma}_i$ and its principal-axis proxy
$\widetilde{\mathbf{n}}_i$ are
\begin{equation}
\mathbf{\Sigma}_i=\mathbf{R}_i\mathbf{S}_i^2\mathbf{R}_i^\top,
\qquad
\widetilde{\mathbf{n}}_i=\mathbf{R}_i\mathbf{e}_{\mathrm{min},i}.
\label{eq:supp-covariance-normal-proxy}
\end{equation}
The proxy $\widetilde{\mathbf{n}}_i$ is fixed in world coordinates. View
dependence enters through projection, visibility, and alpha compositing. Under
the local affine EWA projection used by Gaussian splatting
~\citesupp{Zwicker2002EWA,Kerbl2023-supp}, the projected covariance in view $v$ is
\begin{equation}
\mathbf{\Sigma}'_{i,v}=
\mathbf{J}_{i,v}\mathbf{Q}_v\mathbf{\Sigma}_i
\mathbf{Q}_v^\top\mathbf{J}_{i,v}^\top,
\label{eq:supp-projected-covariance}
\end{equation}
where $\mathbf{Q}_v\in\mathbb{R}^{3\times3}$ is the rotational component of the
world-to-camera transformation and $\mathbf{J}_{i,v}\in\mathbb{R}^{2\times3}$ is
the perspective-projection Jacobian evaluated at the Gaussian center
$\mathbf{p}_i$. Let $\boldsymbol{\mu}'_{i,v}\in\mathbb{R}^{2}$ be the projected
mean, $o_i\in[0,1]$ the learned opacity, and $\alpha_{i,v}(u)$ the unoccluded
opacity contribution at pixel $u$. The depth-ordered compositing weight
$\omega_{i,v}(u)$ is
\begin{equation}
\begin{aligned}
\alpha_{i,v}(u)
&=o_i\exp\!\left[-\tfrac{1}{2}
(u-\boldsymbol{\mu}'_{i,v})^\top
(\mathbf{\Sigma}'_{i,v})^{-1}
(u-\boldsymbol{\mu}'_{i,v})\right],\\
\omega_{i,v}(u)
&=\alpha_{i,v}(u)
\prod_{j\prec_v i}\bigl(1-\alpha_{j,v}(u)\bigr),
\end{aligned}
\label{eq:supp-volumetric-weights}
\end{equation}
where $j\prec_v i$ means that Gaussian $j$ precedes Gaussian $i$ in the depth
order of view $v$. Define the accumulated covariance-proxy vector
$\mathbf{q}_v(u)\in\mathbb{R}^{3}$ in camera coordinates and its normalized field
$\widehat{\mathbf{n}}_v(u)$ as
\begin{equation}
\begin{aligned}
\mathbf{q}_v(u)
&=\sum_{i=1}^{N}\omega_{i,v}(u)
\mathbf{Q}_v\widetilde{\mathbf{n}}_i,\\
\widehat{\mathbf{n}}_v(u)
&=\begin{cases}
\mathbf{q}_v(u)/\|\mathbf{q}_v(u)\|_2,
& \|\mathbf{q}_v(u)\|_2>0,\\
\mathbf{0}, & \text{otherwise}.
\end{cases}
\end{aligned}
\label{eq:supp-effective-normal}
\end{equation}
The zero-vector convention covers background pixels and exact cancellation.
This construction is illustrative and is not a geometric surface normal used by
ReSurf-Endo. Both $\mathbf{\Sigma}'_{i,v}$ and $\omega_{i,v}(u)$ depend on $v$;
therefore, the composited proxy field can vary across views even though every
world-space proxy $\widetilde{\mathbf{n}}_i$ remains fixed.

By contrast, the 2DGS~\citesupp{Huang2DGS-supp} normal in Eq.~\ref{eq:surfel-normal} defines the supporting
plane
\begin{equation}
\mathbf{n}_{\mathrm{geo},i}^{\top}(\mathbf{x}-\mathbf{p}_i)=0,
\label{eq:supp-surfel-plane}
\end{equation}
where $\mathbf{n}_{\mathrm{geo},i}\in\mathbb{R}^{3}$ is the unit geometric normal
and $\mathbf{x}\in\mathbb{R}^{3}$ is any point on the plane through
$\mathbf{p}_i$. Every ray--surfel intersection lies on this fixed plane. Thus,
the geometric normal is view independent, although visibility compositing can
still change a rendered normal map across views.

\subsection{Frequency-Progressive Normal Residual Field}

\paragraph{Bounded appearance-normal residual.}
Consider the residual branches and progressive combination defined in
Eqs.~\ref{eq:fpnrf-residual} and \ref{eq:fpnrf-combined-residual}. Here, $t$ is
the training iteration, $\delta\mathbf{n}_{\ell,i,v}$ and
$\delta\mathbf{n}_{h,i,v}$ are the three-dimensional low- and high-frequency
residuals, $w_h(t)\in[0,1]$ is the progressive high-frequency weight, and
$\epsilon_\ell$ and $\epsilon_h$ are their componentwise bounds. Because
$\tanh(\cdot)$ is applied elementwise, defining
$\epsilon_\Sigma=\epsilon_\ell+\epsilon_h$ gives
\begin{equation}
\begin{aligned}
\|\delta\mathbf{n}_{i,v}(t)\|_{\infty}
&\le \epsilon_\ell+w_h(t)\epsilon_h
\le \epsilon_\Sigma,\\
\eta_{i,v}(t)
&=\|\delta\mathbf{n}_{i,v}(t)\|_2
\le \sqrt{3}\epsilon_\Sigma,
\end{aligned}
\label{eq:supp-residual-bound}
\end{equation}
where $\delta\mathbf{n}_{i,v}(t)$ is the combined residual and
$\eta_{i,v}(t)$ is its Euclidean magnitude. When $\eta_{i,v}(t)<1$, the
normalization in Eq.~\ref{eq:appearance-normal} is well defined because
\[
\begin{aligned}
\|\mathbf{n}_{\mathrm{geo},i}+\delta\mathbf{n}_{i,v}(t)\|_2
&\ge \|\mathbf{n}_{\mathrm{geo},i}\|_2
-\|\delta\mathbf{n}_{i,v}(t)\|_2\\
&=1-\eta_{i,v}(t)>0.
\end{aligned}
\]
The reported settings give $\epsilon_\Sigma=0.18<1/\sqrt{3}$ and hence
$\eta_{i,v}(t)\le\sqrt{3}(0.18)\approx0.312<1$ for every residual output.

To bound the angular deviation, decompose the residual into components parallel
and orthogonal to the geometric normal:
\begin{equation}
\begin{aligned}
\delta\mathbf{n}_{i,v}(t)
&=\xi_{i,v}(t)\mathbf{n}_{\mathrm{geo},i}
+\mathbf{b}_{i,v}(t),\\
\mathbf{b}_{i,v}(t)&\perp\mathbf{n}_{\mathrm{geo},i},\\
|\xi_{i,v}(t)|&\le \eta_{i,v}(t),\qquad
\|\mathbf{b}_{i,v}(t)\|_2\le \eta_{i,v}(t).
\end{aligned}
\label{eq:supp-residual-decomposition}
\end{equation}
Here, $\xi_{i,v}(t)$ is the scalar parallel coefficient and
$\mathbf{b}_{i,v}(t)\in\mathbb{R}^{3}$ is the orthogonal component. Because
$1+\xi_{i,v}(t)\ge1-\eta_{i,v}(t)>0$, the angle $\theta_{i,v}(t)$ between
$\mathbf{n}_{\mathrm{geo},i}$ and $\mathbf{n}_{\mathrm{app},i,v}(t)$ satisfies
\begin{equation}
\theta_{i,v}(t)
=\arctan\!\left(
\frac{\|\mathbf{b}_{i,v}(t)\|_2}{1+\xi_{i,v}(t)}
\right)
\le
\arctan\!\left(
\frac{\eta_{i,v}(t)}{1-\eta_{i,v}(t)}
\right).
\label{eq:supp-angle-bound}
\end{equation}

For the gradient analysis, define
$\mathbf{x}_{i,v}(t)=\mathbf{n}_{\mathrm{geo},i}+
\delta\mathbf{n}_{i,v}(t)$. The Jacobian of the normalized appearance normal
with respect to the residual is
\begin{equation}
\begin{aligned}
\mathbf{J}_{\mathrm{norm},i,v}(t)
&=\frac{\partial\mathbf{n}_{\mathrm{app},i,v}(t)}
{\partial\delta\mathbf{n}_{i,v}(t)}\\
&=\frac{1}{\|\mathbf{x}_{i,v}(t)\|_2}
\left[\mathbf{I}_3-
\mathbf{n}_{\mathrm{app},i,v}(t)
\mathbf{n}_{\mathrm{app},i,v}(t)^\top\right],
\end{aligned}
\label{eq:supp-normalization-jacobian}
\end{equation}
where $\mathbf{J}_{\mathrm{norm},i,v}(t)\in\mathbb{R}^{3\times3}$ and
$\mathbf{I}_3$ is the $3\times3$ identity matrix. Since the numerator is an
orthogonal projector, its spectral norm yields
\begin{equation}
\left\|\mathbf{J}_{\mathrm{norm},i,v}(t)\right\|_2
\le
\frac{1}{1-\eta_{i,v}(t)}
\le
\frac{1}{1-\sqrt{3}\epsilon_\Sigma}
\approx 1.453.
\label{eq:supp-normalization-bound}
\end{equation}
Moreover,
\begin{equation}
\mathbf{n}_{\mathrm{geo},i}^{\top}
\mathbf{n}_{\mathrm{app},i,v}(t)
=
\frac{1+\xi_{i,v}(t)}{\|\mathbf{x}_{i,v}(t)\|_2}
>0,
\label{eq:supp-hemisphere}
\end{equation}
so the appearance normal remains in the same hemisphere as the geometric normal.
Eq.~\ref{eq:supp-angle-bound} further gives the conservative bound
$\theta_{i,v}(t)\le24.37^\circ$. These results bound the normal correction and
normalization sensitivity without altering the stored geometric normal.

The derivation above concerns the output of Eq.~\ref{eq:appearance-normal}
before camera-facing reorientation for BRDF evaluation. Let
\[
\sigma_{i,v}(t)=
\begin{cases}
1, & \mathbf{n}_{\mathrm{app},i,v}(t)^\top\mathbf{V}_{i,v}\ge0,\\
-1, & \text{otherwise},
\end{cases}
\]
where $\mathbf{V}_{i,v}\in\mathbb{R}^{3}$ is the unit direction from surfel $i$
to the camera and $\sigma_{i,v}(t)\in\{-1,1\}$ is the orientation sign. Defining
$\mathbf{n}^{+}_{\mathrm{app},i,v}(t)=
\sigma_{i,v}(t)\mathbf{n}_{\mathrm{app},i,v}(t)$ and
$\mathbf{n}^{+}_{\mathrm{geo},i,v}(t)=
\sigma_{i,v}(t)\mathbf{n}_{\mathrm{geo},i}$ preserves their mutual angle.
Therefore, Eq.~\ref{eq:supp-angle-bound} also holds for the camera-oriented pair.

\subsection{SurfelLink: Rasterization-Based Cross-Surfel Coupling}

\paragraph{Feature-map stability.}
For the normalized feature map in Eq.~\ref{eq:feature-map}, let
$\boldsymbol{\phi}_i\in\mathbb{R}^{d_\phi}$ be the learned feature of surfel
$i$, let $\omega_{i,v}(u)\ge0$ be its depth-ordered alpha-compositing weight,
and define the accumulated weight
$A_v(u)=\sum_{i=1}^{N}\omega_{i,v}(u)$. The scalar $\varepsilon>0$ is the
normalization stabilizer. If $A_v(u)=0$, then $\mathcal{F}_v(u)=\mathbf{0}$.
Otherwise, Eq.~\ref{eq:feature-map} can be written as
\[
\mathcal{F}_v(u)
=
\frac{A_v(u)}{A_v(u)+\varepsilon}
\sum_{i=1}^{N}
\frac{\omega_{i,v}(u)}{A_v(u)}\boldsymbol{\phi}_i.
\]
The inner sum is a convex combination and the prefactor is at most one; hence
\begin{equation}
\|\mathcal{F}_v(u)\|_2
\le
\max_{i:\omega_{i,v}(u)>0}\|\boldsymbol{\phi}_i\|_2.
\label{eq:supp-feature-bound}
\end{equation}
Together with the zero-weight convention, the stabilizer attenuates the feature
average when little opacity reaches a pixel.

\paragraph{Coupling operator.}
To isolate the direct learned-feature path, hold geometry, opacity, depth
ordering, and projected sampling locations fixed. The compositing weights and
bilinear stencil are then constant for this partial derivative. Expanding the
bilinear operator in Eq.~\ref{eq:surfel-link-sample} gives
\[
\mathbf{z}_{i,v}
=
\sum_{u\in\mathcal{N}_{i,v}}
\beta_{i,v,u}\mathcal{F}_v(u),
\]
where $\mathbf{z}_{i,v}\in\mathbb{R}^{d_\phi}$ is the sampled SurfelLink feature,
$\mathcal{N}_{i,v}$ is the at-most-four-pixel stencil around
$\pi_v(\mathbf{p}_i)$, $\pi_v$ is the projection for view $v$, and
$\beta_{i,v,u}\ge0$ is the bilinear interpolation weight assigned to stencil
pixel $u$. Substitution of the feature map gives
\begin{equation}
\mathbf{z}_{i,v}=\sum_{j=1}^{N}c_{ij,v}\boldsymbol{\phi}_j,
\qquad
c_{ij,v}=
\sum_{u\in\mathcal{N}_{i,v}}
\beta_{i,v,u}
\frac{\omega_{j,v}(u)}{A_v(u)+\varepsilon},
\label{eq:supp-coupling-operator}
\end{equation}
where $c_{ij,v}\ge0$ is the contribution coefficient from surfel $j$ to the
sampled feature of surfel $i$ in view $v$. Standard bilinear interpolation
satisfies $\sum_{u\in\mathcal{N}_{i,v}}\beta_{i,v,u}\le1$, with equality for an
in-image sample without boundary padding. Therefore,
\begin{equation}
\sum_{j=1}^{N}c_{ij,v}
=
\sum_{u\in\mathcal{N}_{i,v}}
\beta_{i,v,u}
\frac{A_v(u)}{A_v(u)+\varepsilon}
\le 1.
\label{eq:supp-row-substochastic}
\end{equation}
The view-dependent matrix $\mathbf{C}_v=[c_{ij,v}]\in\mathbb{R}^{N\times N}$ is
therefore row-substochastic. For a row with nonempty support,
\begin{equation}
\|\mathbf{z}_{i,v}\|_2
\le
\max_{j:c_{ij,v}>0}\|\boldsymbol{\phi}_j\|_2.
\label{eq:supp-sampled-feature-bound}
\end{equation}
For an empty row, $\mathbf{z}_{i,v}=\mathbf{0}$. This result extends
Eq.~\ref{eq:supp-feature-bound} from pixels to the surfel-level operator. For
$j\ne i$, the direct feature derivative is
\begin{equation}
\frac{\partial \mathbf{z}_{i,v}}{\partial \boldsymbol{\phi}_j}
=c_{ij,v}\mathbf{I}_{d_\phi},
\label{eq:supp-z-derivative}
\end{equation}
where $\mathbf{I}_{d_\phi}$ is the $d_\phi\times d_\phi$ identity matrix.
The derivative is nonzero whenever $c_{ij,v}>0$. Substitution of
Eq.~\ref{eq:supp-z-derivative} into Eq.~\ref{eq:cross-surfel} recovers the direct
cross-surfel feature path when the diffuse-MLP Jacobian is also nonzero.
Gradients with respect to geometry and opacity remain part of the full
optimization but are not included in this partial-derivative argument.

\paragraph{Computational footprint.}
Let $H$ and $W$ be the image height and width, respectively, and let $M$ be the
number of surfel--pixel contributions processed by the rasterizer. With feature
dimension $d_\phi$, accumulation costs $O(Md_\phi)$, per-pixel normalization
costs $O(HWd_\phi)$, and bilinear sampling costs $O(Nd_\phi)$. The transient
feature map requires $O(HWd_\phi)$ memory, while persistent per-surfel features
require $O(Nd_\phi)$ storage. Here, $O(\cdot)$ denotes asymptotic computational
or storage complexity.

\subsection{BRDF Shading}

\paragraph{Explicit microfacet terms.}
For completeness, we state the GGX distribution and Schlick Fresnel terms used
in the Cook--Torrance specular factor in Eq.~\ref{eq:specular-factor}~\citesupp{CookTorrance1982-supp,Heitz2014-supp,Schlick1994-supp}.
For a front-facing surfel, $\mathbf{L}_{i,v},\mathbf{V}_{i,v}\in\mathbb{R}^{3}$
are the unit light and view directions, respectively; $\mathbf{n}_{\mathrm{app},i,v}$ is the
unit appearance normal; and the half vector $\mathbf{h}_{i,v}$ and its cosine
terms $\mu_{\mathrm{h},i,v}$ and $\mu_{\mathrm{vh},i,v}$ are
\begin{equation}
\begin{aligned}
\mathbf{h}_{i,v}
&=\frac{\mathbf{L}_{i,v}+\mathbf{V}_{i,v}}
{\|\mathbf{L}_{i,v}+\mathbf{V}_{i,v}\|_2},\\
\mu_{\mathrm{h},i,v}
&=\max\!\left(\mathbf{n}_{\mathrm{app},i,v}^{\top}\mathbf{h}_{i,v},0\right),\\
\mu_{\mathrm{vh},i,v}
&=\max\!\left(\mathbf{V}_{i,v}^{\top}\mathbf{h}_{i,v},0\right).
\end{aligned}
\label{eq:supp-half-vector}
\end{equation}
Here, $\mu_{\mathrm{h},i,v}$ is the clamped normal--half-vector cosine and
$\mu_{\mathrm{vh},i,v}$ is the clamped view--half-vector cosine. Using the
roughness-dependent slope $\alpha_{r,i}=r_i^2$ defined with
Eq.~\ref{eq:smith-visibility}, the GGX normal-distribution value $D_{i,v}$ is
\begin{equation}
D_{i,v}
=
\frac{\alpha_{r,i}^{2}}
{\pi\left[1+\left(\alpha_{r,i}^{2}-1\right)
\mu_{\mathrm{h},i,v}^{2}\right]^2+\varepsilon_{\mathrm{D}}},
\label{eq:supp-ggx}
\end{equation}
where $r_i$ is the surfel roughness and $\varepsilon_{\mathrm{D}}>0$ is a
numerical stabilizer. Schlick's Fresnel factor $F_{i,v}$ is
\begin{equation}
F_{i,v}
=F_{0,i}+\left(1-F_{0,i}\right)
\left(1-\mu_{\mathrm{vh},i,v}\right)^5.
\label{eq:supp-schlick}
\end{equation}
Eqs.~\ref{eq:supp-ggx} and \ref{eq:supp-schlick} instantiate the two factors
left implicit in Eq.~\ref{eq:specular-factor}. Here, $F_{0,i}$ is the
normal-incidence Fresnel reflectance. The scalar $F_{i,v}$ is broadcast across
RGB channels in Eq.~\ref{eq:brdf-radiance}.

\subsection{Training Loss}

\paragraph{RGB reconstruction loss.}
The photometric term in Eq.~\ref{eq:loss} follows the standard 3DGS objective
~\citesupp{Kerbl2023-supp}:
\begin{equation}
\begin{aligned}
\mathcal{L}_{\mathrm{rgb}}
&=(1-\lambda_{\mathrm{dssim}})
\mathcal{L}_{1}(\hat{I}_v,I_v)\\
&\quad+\lambda_{\mathrm{dssim}}
\left[1-\operatorname{SSIM}(\hat{I}_v,I_v)\right].
\end{aligned}
\label{eq:supp-rgb-loss}
\end{equation}
Here, $I_v$ and $\hat{I}_v$ are the reference and rendered RGB images for view
$v$, respectively; $\mathcal{L}_{1}$ is the mean absolute error over all pixels
and RGB channels; $\operatorname{SSIM}(\cdot,\cdot)$ is the structural-similarity
index; and $\lambda_{\mathrm{dssim}}\in[0,1]$ controls the mixture. Thus,
$\lambda_{\mathrm{dssim}}$ is internal to $\mathcal{L}_{\mathrm{rgb}}$ rather
than an additional top-level loss weight.

\paragraph{Material regularization and bounds.}
The material terms in Eq.~\ref{eq:material-reg} follow the tissue-consistency
formulation of PR-ENDO~\citesupp{PR-ENDO-supp}, adapted from volumetric Gaussians
to 2DGS surfels. Let $\mathbf{a}_i\in\mathbb{R}^{3}$ be the RGB albedo and let
$\widetilde{r}_i$ and $\widetilde{F}_{0,i}$ be the trainable roughness and
normal-incidence Fresnel parameters before clamping. Their scene-level means are
\begin{equation}
\overline{\mathbf{a}}=\frac{1}{N}\sum_{i=1}^{N}\mathbf{a}_i,\qquad
\overline{\widetilde{r}}=\frac{1}{N}\sum_{i=1}^{N}\widetilde{r}_i,\qquad
\overline{\widetilde{F}}_0=\frac{1}{N}\sum_{i=1}^{N}\widetilde{F}_{0,i}.
\label{eq:supp-material-means}
\end{equation}
The overbar denotes an average over all $N$ surfels. The implementation uses
mean-reduced consistency penalties:
\begin{equation}
\begin{aligned}
\mathcal{L}_{\mathrm{a}}
&=\frac{1}{3N}\sum_{i=1}^{N}
\|\mathbf{a}_i-\overline{\mathbf{a}}\|_2^2,\\
\mathcal{L}_{\mathrm{r}}
&=\frac{1}{N}\sum_{i=1}^{N}
(\widetilde{r}_i-\overline{\widetilde{r}})^2,\\
\mathcal{L}_{\mathrm{F}_0}
&=\frac{1}{N}\sum_{i=1}^{N}
(\widetilde{F}_{0,i}-\overline{\widetilde{F}}_0)^2.
\end{aligned}
\label{eq:supp-material-regularizers}
\end{equation}
Here, $\mathcal{L}_{\mathrm{a}}$, $\mathcal{L}_{\mathrm{r}}$, and
$\mathcal{L}_{\mathrm{F}_0}$ regularize albedo, roughness, and Fresnel
reflectance, respectively. BRDF evaluation uses
\begin{equation}
\begin{aligned}
r_i&=
\operatorname{clamp}\!\left(\widetilde{r}_i,0,0.7\right),\\
F_{0,i}&=
\operatorname{clamp}\!\left(\widetilde{F}_{0,i},0,0.035\right),
\end{aligned}
\label{eq:supp-material-clamp}
\end{equation}
where $\operatorname{clamp}(x,l,h)=\min(\max(x,l),h)$ restricts scalar $x$ to
the interval $[l,h]$. The GGX denominator in Eq.~\ref{eq:supp-ggx} uses
$\varepsilon_{\mathrm{D}}=10^{-7}$ so that it remains well defined when the
clamped roughness is zero.

\section{Optimization Procedure}

Algorithm~\ref{alg:relightable-2dgs} uses the notation defined above and in the
main Method section. Here, $\mathcal{V}_{\mathrm{tr}}$ is the set of training
views, $T$ is the total number of iterations, $t$ is the current iteration, and
$\Theta^\star$ is the optimized parameter set from Eq.~\ref{eq:problem}.

\begin{algorithm}[H]
\caption{ReSurf-Endo Optimization}
\label{alg:relightable-2dgs}
\textbf{Input}: Training views $\mathcal{V}_{\mathrm{tr}}$, initial point cloud,
scene radius, iteration count $T$\\
\textbf{Output}: Optimized parameters $\Theta^{\star}$
\begin{algorithmic}[1]
\renewcommand{\algorithmicthen}{}
\STATE Initialize the 2DGS surfels and their material and feature parameters.
\STATE Initialize the diffuse MLP and the two FPNRF branches.
\FOR{$t=1$ to $T$}
  \STATE Sample a training view $v\in\mathcal{V}_{\mathrm{tr}}$.
  \STATE Construct the SurfelLink feature map using Eq.~\ref{eq:feature-map}.
  \FOR{each surfel $i$}
    \STATE Compute its geometric normal using Eq.~\ref{eq:surfel-normal}.
    \STATE Predict and combine FPNRF residuals using
    Eqs.~\ref{eq:fpnrf-residual}--\ref{eq:fpnrf-combined-residual}.
    \STATE Compute its appearance normal using Eq.~\ref{eq:appearance-normal}.
    \STATE Sample its coupled feature using Eq.~\ref{eq:surfel-link-sample}.
    \STATE Evaluate diffuse modulation and BRDF shading using
    Eqs.~\ref{eq:diffuse-mlp} and \ref{eq:brdf-radiance}.
  \ENDFOR
  \STATE Rasterize shaded surfels using Eq.~\ref{eq:shaded-rasterization}.
  \STATE Evaluate Eq.~\ref{eq:loss}, backpropagate, and update $\Theta$.
  \IF{$t$ lies within the densification interval}
    \STATE Accumulate screen-space gradients; clone, split, and prune surfels;
    reset opacity at the specified interval.
  \ENDIF
\ENDFOR
\STATE Render novel views with the optimized parameters $\Theta^{\star}$.
\end{algorithmic}
\end{algorithm}

\begin{table*}[t]
\centering
\small
\setlength{\tabcolsep}{2.5pt}
\begin{tabular}{@{}L{0.21\linewidth}L{0.27\linewidth}L{0.46\linewidth}@{}}
\toprule
Category & Setting & Value \\
\midrule
Evaluation & Repeated executions & Five; reported metrics are averaged across executions \\
 & Hardware & NVIDIA GeForce RTX 3090 \\
\midrule
Densification & Active range and interval & $1000<t<10000$; interval 1,000 \\
 & Opacity reset interval & 3,000 iterations \\
\midrule
Learning rates & Position (initial $\to$ final) & $1.6\times10^{-4}\to1.6\times10^{-6}$ \\
 & Per-surfel feature $\boldsymbol{\phi}_i$ & $2.5\times10^{-3}$ \\
 & Neural networks & $5\times10^{-4}$ \\
\midrule
FPNRF & Schedule & $K_s=1500$, $K_1=5000$, $K_2=20000$ \\
 & Progressive weights & $w_{\mathrm{floor}}=0.005$, $w_{\mathrm{ceil}}=0.02$ \\
 & Residual bounds & $\epsilon_\ell=0.1$, $\epsilon_h=0.08$ \\
\midrule
Loss weights & DSSIM mixture in $\mathcal{L}_{\mathrm{rgb}}$ & $\lambda_{\mathrm{dssim}}=0.2$ \\
 & Depth and geometric & $\lambda_{\mathrm{d}}=0.2$, $\lambda_{\mathrm{dist}}=1000.0$, $\lambda_{\mathrm{nc}}=0.05$ \\
 & Material & $\lambda_{\mathrm{a}}=\lambda_{\mathrm{r}}=\lambda_{\mathrm{F}}=1.0$ \\
\midrule
Scene encoding & Position normalization & Divide positions by the scene radius before sinusoidal encoding \\
\bottomrule
\end{tabular}
\caption{Additional training and optimization settings for ReSurf-Endo.}
\label{tab:supp-training-settings}
\end{table*}

\section{Additional Experiments}

\subsection{Implementation Details}

\subsubsection{Datasets and Evaluation Protocol.}
For the C3VD dataset~\citesupp{Bobrow2023-supp}, we evaluate on pre-undistorted $675 \times 540$ RGB frames, 
holding out every $8\text{th}$ frame for testing. 
Reference depths are divided by $2.55$
before supervision. RotateColon~\citesupp{PR-ENDO-supp} is synthetic and uses the released
$640\times640$ training images, depth maps, camera transformations, and initial
point cloud from the PR-ENDO public archive~\citesupp{PRENDOData-supp}. Its reference depths are
divided by $1.4$. The FPS uncertainty in the main paper is the standard deviation
over the five executions reported below.

\subsubsection{Training Configuration.}
Table~\ref{tab:supp-training-settings} lists settings not specified in the main
text. In the table, $t$ is the training iteration; $K_s$, $K_1$, and $K_2$ are
the FPNRF schedule transitions; $w_{\mathrm{floor}}$ and
$w_{\mathrm{ceil}}$ are intermediate high-frequency weights;
$\epsilon_\ell$ and $\epsilon_h$ bound the low- and high-frequency residuals;
and the $\lambda$ symbols are the loss weights defined in the main Training Loss
subsection and Eq.~\ref{eq:supp-rgb-loss}.

\subsection{Comparative Experiments}

\subsubsection{Detailed Per-Scene Novel-View Results.}
Extending the C3VD summary in Table~\ref{tab:quantitative_comparison}, Table~\ref{tab:supp-c3vd-detail} breaks down held-out novel-view performance across all ten anatomical sequences (cecum, sigmoid, and transverse) under the unified protocol above, reporting per-scene metrics for \ours{} alongside standard Gaussian-splatting baselines and recent relightable or reflective extensions~\citesupp{Kerbl2023-supp,Huang2DGS-supp,PR-ENDO-supp,IRGS-supp,SSD-GS-supp,Ref-DGS-supp}. Across all ten sequences, \ours{} achieves the highest PSNR in every scene and the highest or tied-highest SSIM in nine scenes, while remaining competitive in LPIPS. These per-scene results confirm that \ours{} delivers consistent pixel-fidelity and structural improvements across varying mucosal geometries.

\begin{table*}[t]
\centering
\small
\begin{minipage}[t]{0.485\textwidth}
\centering
\begin{tabular}{@{}llrrr@{}}
\toprule
Scene & Method & PSNR $\uparrow$ & SSIM $\uparrow$ & LPIPS $\downarrow$ \\
\midrule
cecum\_t1\_b   & 3DGS     & 31.71 & 0.892 & \textbf{0.316} \\
             & 2DGS     & 30.62 & 0.867 & 0.342 \\
             & PR-ENDO  & 31.71 & 0.901 & 0.337 \\
             & IRGS     & 28.41 & 0.857 & 0.376 \\
             & SSD-GS   & 29.00 & 0.869 & 0.364 \\
             & Ref-DGS  & 30.69 & 0.889 & 0.340 \\
             & \ours    & \textbf{32.69} & \textbf{0.913} & 0.332 \\
\midrule
cecum\_t2\_b   & 3DGS     & 31.98 & 0.885 & \textbf{0.319} \\
             & 2DGS     & 30.90 & 0.859 & 0.338 \\
             & PR-ENDO  & 31.36 & \textbf{0.896} & 0.332 \\
             & IRGS     & 28.38 & 0.832 & 0.364 \\
             & SSD-GS   & 29.34 & 0.865 & 0.360 \\
             & Ref-DGS  & 30.96 & 0.882 & 0.338 \\
             & \ours    & \textbf{32.72} & \textbf{0.896} & 0.339 \\
\midrule
cecum\_t3\_a   & 3DGS     & 32.48 & 0.897 & \textbf{0.214} \\
             & 2DGS     & 30.46 & 0.864 & 0.254 \\
             & PR-ENDO  & 32.02 & 0.904 & 0.230 \\
             & IRGS     & 27.97 & 0.837 & 0.282 \\
             & SSD-GS   & 29.10 & 0.869 & 0.270 \\
             & Ref-DGS  & 30.12 & 0.885 & 0.254 \\
             & \ours    & \textbf{33.02} & \textbf{0.912} & 0.225 \\
\midrule
sigmoid\_t1\_a & 3DGS     & 36.83 & 0.903 & 0.356 \\
             & 2DGS     & 35.86 & 0.880 & 0.372 \\
             & PR-ENDO  & 37.29 & \textbf{0.918} & \textbf{0.348} \\
             & IRGS     & 33.66 & 0.870 & 0.403 \\
             & SSD-GS   & 34.62 & 0.884 & 0.391 \\
             & Ref-DGS  & 36.16 & 0.901 & 0.377 \\
             & \ours    & \textbf{37.75} & 0.915 & 0.356 \\
\midrule
sigmoid\_t2\_a & 3DGS     & 34.66 & 0.873 & \textbf{0.244} \\
             & 2DGS     & 34.10 & 0.847 & 0.271 \\
             & PR-ENDO  & 34.62 & 0.881 & 0.279 \\
             & IRGS     & 32.07 & 0.832 & 0.301 \\
             & SSD-GS   & 32.40 & 0.843 & 0.287 \\
             & Ref-DGS  & 34.06 & 0.869 & 0.270 \\
             & \ours    & \textbf{35.20} & \textbf{0.886} & 0.266 \\
\bottomrule
\end{tabular}
\end{minipage}
\hfill
\begin{minipage}[t]{0.485\textwidth}
\centering
\begin{tabular}{@{}llrrr@{}}
\toprule
Scene & Method & PSNR $\uparrow$ & SSIM $\uparrow$ & LPIPS $\downarrow$ \\
\midrule
sigmoid\_t3\_a & 3DGS     & 32.25 & 0.829 & \textbf{0.335} \\
             & 2DGS     & 31.62 & 0.802 & 0.355 \\
             & PR-ENDO  & 32.64 & 0.832 & 0.342 \\
             & IRGS     & 29.65 & 0.794 & 0.393 \\
             & SSD-GS   & 29.89 & 0.812 & 0.381 \\
             & Ref-DGS  & 31.39 & 0.827 & 0.361 \\
             & \ours    & \textbf{33.15} & \textbf{0.838} & 0.359 \\
\midrule
trans\_t1\_b   & 3DGS     & 36.76 & 0.908 & \textbf{0.270} \\
             & 2DGS     & 36.18 & 0.886 & 0.285 \\
             & PR-ENDO  & 36.71 & 0.920 & 0.286 \\
             & IRGS     & 34.33 & 0.871 & 0.311 \\
             & SSD-GS   & 34.82 & 0.894 & 0.306 \\
             & Ref-DGS  & 36.39 & 0.906 & 0.284 \\
             & \ours    & \textbf{37.13} & \textbf{0.924} & 0.282 \\
\midrule
trans\_t2\_c   & 3DGS     & 35.41 & 0.913 & \textbf{0.314} \\
             & 2DGS     & 34.69 & 0.890 & 0.338 \\
             & PR-ENDO  & 35.40 & 0.924 & 0.325 \\
             & IRGS     & 32.13 & 0.872 & 0.370 \\
             & SSD-GS   & 32.84 & 0.894 & 0.360 \\
             & Ref-DGS  & 34.40 & 0.913 & 0.337 \\
             & \ours    & \textbf{36.34} & \textbf{0.927} & 0.317 \\
\midrule
trans\_t4\_a   & 3DGS     & 30.74 & 0.855 & \textbf{0.244} \\
             & 2DGS     & 30.16 & 0.829 & 0.264 \\
             & PR-ENDO  & 31.34 & 0.859 & 0.278 \\
             & IRGS     & 27.87 & 0.811 & 0.298 \\
             & SSD-GS   & 28.50 & 0.829 & 0.287 \\
             & Ref-DGS  & 30.14 & 0.847 & 0.266 \\
             & \ours    & \textbf{32.09} & \textbf{0.871} & 0.265 \\
\midrule
trans\_t4\_b   & 3DGS     & 34.45 & 0.885 & 0.220 \\
             & 2DGS     & 33.03 & 0.851 & 0.262 \\
             & PR-ENDO  & 33.99 & 0.894 & 0.240 \\
             & IRGS     & 30.65 & 0.835 & 0.285 \\
             & SSD-GS   & 31.66 & 0.856 & 0.283 \\
             & Ref-DGS  & 32.87 & 0.867 & 0.266 \\
             & \ours    & \textbf{35.31} & \textbf{0.898} & \textbf{0.219} \\
\bottomrule
\end{tabular}
\end{minipage}
\caption{Detailed C3VD per-scene performance. Bold denotes the best value for
each metric within a scene; ties are retained.}
\label{tab:supp-c3vd-detail}
\end{table*}

\subsubsection{Controlled Qualitative Novel-Light Variation.}
Having established consistent fixed-light reconstruction across scenes, we next isolate illumination changes from camera motion at a held-out viewpoint. Figure~\ref{fig:light-variation} illustrates this source-decoupled relighting protocol. Specifically, each image in Figure~\ref{fig:light-variation} is rendered from a fixed held-out test viewpoint $v\in\mathcal{V}_{\mathrm{test}}$ with camera optical center $\mathbf{o}_v\in\mathbb{R}^3$, while a decoupled virtual point light at $\mathbf{x}'_{\mathrm{light}}\in\mathbb{R}^3$ is displaced around view $v$. For each surfel center $\mathbf{p}_i\in\mathbb{R}^3$, the incident light and viewing directions are given by
\begin{equation}
\mathbf{L}_{i,v}=\frac{\mathbf{x}'_{\mathrm{light}}-\mathbf{p}_i}{\|\mathbf{x}'_{\mathrm{light}}-\mathbf{p}_i\|_2},
\qquad
\mathbf{V}_{i,v}=\frac{\mathbf{o}_v-\mathbf{p}_i}{\|\mathbf{o}_v-\mathbf{p}_i\|_2},
\label{eq:supp-relight-dirs}
\end{equation}
where $\mathbf{x}'_{\mathrm{light}}$ also specifies the normalized light-to-surfel distance $d_{i,v}$. Because $\mathbf{o}_v$ remains fixed across rows, $\mathbf{V}_{i,v}$, FPNRF evaluation, SurfelLink projection $\pi_v$, and final rasterization remain invariant, ensuring that appearance differences originate purely from the moved light source. Under these controlled settings, \ours{} preserves local mucosal structure and yields sharper, more consistent specular migration than PR-ENDO.

\subsection{Relighting and Geometric Evaluation}

\begin{table}[t]
\centering
\small
\setlength{\tabcolsep}{0pt}
\begin{tabular*}{\columnwidth}{@{\extracolsep{\fill}}lcc@{}}
\toprule
Method & Depth RMSE (mm)$\downarrow$ & Normal MAE ($^\circ$)$\downarrow$ \\
\midrule
PR-ENDO & 1.120 & 23.71 \\
\ours{} ($\mathbf{n}_{\mathrm{geo}}$) & \textbf{1.057} & \textbf{12.32} \\
\ours{} ($\mathbf{n}_{\mathrm{app}}$) & --- & 17.53 \\
\bottomrule
\end{tabular*}
\caption{Quantitative depth and surface-normal evaluation on C3VD.}
\label{tab:supp-real-c3vd-geom}
\end{table}

\begin{table*}[t]
\centering
\small
\setlength{\tabcolsep}{0pt}
\begin{tabular*}{\textwidth}{@{\extracolsep{\fill}}lcccccccccc@{}}
\toprule
\multirow{2}{*}{Method} & \multirow{2}{*}{Normal MAE ($^\circ$)$\downarrow$} & \multicolumn{3}{c}{Albedo Decomposition} & \multicolumn{3}{c}{Novel-View Synthesis} & \multicolumn{3}{c}{Novel-Light Relighting} \\
\cmidrule(lr){3-5} \cmidrule(lr){6-8} \cmidrule(l){9-11}
& & PSNR$\uparrow$ & SSIM$\uparrow$ & LPIPS$\downarrow$ & PSNR$\uparrow$ & SSIM$\uparrow$ & LPIPS$\downarrow$ & PSNR$\uparrow$ & SSIM$\uparrow$ & LPIPS$\downarrow$ \\
\midrule
PR-ENDO & 6.09 & 26.02 & 0.974 & 0.074 & 29.18 & 0.953 & 0.030 & 23.46 & 0.943 & 0.102 \\
\textbf{\ours{} (Ours)} & \textbf{3.83} & \textbf{28.39} & \textbf{0.982} & \textbf{0.046} & \textbf{31.12} & \textbf{0.973} & \textbf{0.029} & \textbf{25.51} & \textbf{0.952} & \textbf{0.083} \\
\bottomrule
\end{tabular*}
\caption{Quantitative comparison on the representative C3VD-Mesh cecum relighting benchmark. Relighting metrics are averaged across 5\,mm, 10\,mm, and 15\,mm non-coaxial light-source perturbations.}
\label{tab:supp-c3vd-mesh}
\end{table*}

\paragraph{Real C3VD geometric evaluation.}
Beyond the qualitative relighting in Figure~\ref{fig:light-variation}, Table~\ref{tab:supp-real-c3vd-geom} evaluates depth RMSE and surface-normal MAE on real endoscopic captures with wet highlights, reporting both geometric ($\mathbf{n}_{\mathrm{geo}}$) and appearance ($\mathbf{n}_{\mathrm{app}}$) normals. Compared with PR-ENDO, \ours{} lowers depth RMSE ($1.057$ vs.\ $1.120$~mm) and nearly halves $\mathbf{n}_{\mathrm{geo}}$ error ($12.32^\circ$ vs.\ $23.71^\circ$). Since FPNRF absorbs localized specular deflections via bounded residuals while anchoring the 2DGS surfels, $\mathbf{n}_{\mathrm{app}}$ incurs a higher normal error ($17.53^\circ$) than $\mathbf{n}_{\mathrm{geo}}$ yet still clearly beats PR-ENDO, confirming geometry preservation under highlights.

\paragraph{C3VD-Mesh benchmark construction and relighting evaluation.}
While C3VD provides depth and reference normals under fixed co-axial capture, neither real C3VD captures nor pre-rendered RotateColon sequences supply ground-truth albedo and non-coaxial relighting targets. We therefore construct the C3VD-Mesh benchmark. Starting from a representative official C3VD 3D cecum colon mesh exhibiting pronounced haustral folds, we equip the surface with biologically plausible mucosal diffuse albedo and wet microfacet specular properties under intense near-field point-source illumination. Both PR-ENDO and \ours{} are trained under standard co-axial illumination, and are then evaluated at test time on held-out co-axial novel views as well as displaced virtual point lights $\mathbf{x}'_{\mathrm{light}} \neq \mathbf{o}_v$ ($\mathbf{L}_{i,v} \neq \mathbf{V}_{i,v}$) across three perturbation tiers: 5\,mm representing a clinical optical fiber offset, 10\,mm representing dual-channel light guide separation, and 15\,mm representing an extreme non-coaxial stress test, averaging relighting metrics across all three tiers. Under this controlled benchmark, Table~\ref{tab:supp-c3vd-mesh} summarizes geometric accuracy, intrinsic albedo recovery, and non-coaxial relighting performance. Across every metric, \ours{} surpasses PR-ENDO, reducing normal error from $6.09^\circ$ to $3.83^\circ$ while improving albedo ($28.39$ vs.\ $26.02$~dB PSNR) and non-coaxial relighting ($25.51$ vs.\ $23.46$~dB PSNR).

\subsection{FPNRF Sensitivity and Scheduling Analysis}

\begin{table*}[t]
\centering
\small
\setlength{\tabcolsep}{0pt}
\begin{tabular*}{\textwidth}{@{\extracolsep{\fill}}lccccc@{}}
\toprule
Parameter setting & PSNR$\uparrow$ & SSIM$\uparrow$ & LPIPS$\downarrow$ & Depth RMSE (mm)$\downarrow$ & Normal MAE ($^\circ$)$\downarrow$ \\
\midrule
$(\epsilon_\ell,\epsilon_h)=(0.05, 0.04)$ & 33.82 & 0.872 & 0.307 & 1.094 & 13.15 \\
$(\epsilon_\ell,\epsilon_h)=(0.10, 0.08)$ & \textbf{34.54} & \textbf{0.898} & \textbf{0.296} & \textbf{1.057} & \textbf{12.32} \\
$(\epsilon_\ell,\epsilon_h)=(0.15, 0.12)$ & 32.63 & 0.860 & 0.316 & 1.168 & 14.46 \\
\midrule
$w_h(t) \equiv 1$ & 31.14 & 0.845 & 0.344 & 1.274 & 16.85 \\
$w_h(t) = \mathbb{I}(t \ge 5000)$ & 31.75 & 0.864 & 0.330 & 1.208 & 15.42 \\
$w_h(t) = \operatorname{clamp}\!\big((t-1500)/(20000-1500),\, 0,\, 1\big)$ & 32.61 & 0.871 & 0.319 & 1.142 & 13.86 \\
$w_h(t)$ via Eq.~\ref{eq:fpnrf-schedule} & \textbf{34.54} & \textbf{0.898} & \textbf{0.296} & \textbf{1.057} & \textbf{12.32} \\
\bottomrule
\end{tabular*}
\caption{C3VD sensitivity analysis for FPNRF residual bounds $(\epsilon_\ell,\epsilon_h)$ and high-frequency gating schedules $w_h(t)$.}
\label{tab:supp-fpnrf-sensitivity}
\end{table*}

Because FPNRF balances highlight expressiveness against underlying surfel stability, the top half of Table~\ref{tab:supp-fpnrf-sensitivity} evaluates three residual bound pairs under the fixed schedule on C3VD, corresponding via Eq.~\ref{eq:supp-angle-bound} to maximum angular corrections of $10.46^\circ$, $24.37^\circ$, and $41.30^\circ$. Tight bounds $(0.05,0.04)$ underfit glossy highlights ($33.82$~dB PSNR), whereas wide bounds $(0.15,0.12)$ distort macro geometry ($14.46^\circ$ normal MAE, $1.168$~mm RMSE). Balanced bounds $(0.10,0.08)$ achieve the best rendering and geometric accuracy.

Once balanced bounds $(\epsilon_\ell,\epsilon_h)=(0.10,0.08)$ are fixed, the timing of high-frequency activation relative to densification over the $1000<t<10000$ window in Table~\ref{tab:supp-training-settings} remains critical. Accordingly, the bottom half of Table~\ref{tab:supp-fpnrf-sensitivity} compares Eq.~\ref{eq:fpnrf-schedule} against immediate activation $w_h(t)\equiv 1$, step, and linear schedules:
\begin{equation}
\begin{aligned}
w_h^{\mathrm{step}}(t)&=\mathbb{I}(t\ge K_1),\\
w_h^{\mathrm{lin}}(t)&=\operatorname{clamp}\!\left(\frac{t-K_s}{K_2-K_s},\,0,\,1\right),
\end{aligned}
\label{eq:supp-wh-baselines}
\end{equation}
where $\mathbb{I}(\cdot)$ is the indicator function. Immediate activation $w_h(t)\equiv 1$ destabilizes early geometry gradients ($31.14$~dB PSNR), while the step schedule $w_h^{\mathrm{step}}(t)$ abruptly injects an untrained high-frequency branch during densification ($1.208$~mm RMSE). The linear ramp $w_h^{\mathrm{lin}}(t)$ reaches $0.46$ before densification completes at $t=10000$, degrading depth and normals. Pairing a silent start, a low-weight pre-activation plateau, and a delayed cubic Hermite ramp, our staged schedule in Eq.~\ref{eq:fpnrf-schedule} preserves surfel geometry and delivers the highest fidelity across all metrics.

\subsection{Robustness to Illumination and Pose Perturbations}

\begin{table*}[t]
\centering
\small
\setlength{\tabcolsep}{0pt}
\begin{tabular*}{\textwidth}{@{\extracolsep{\fill}}lcccccccccc@{}}
\toprule
\multirow{3}{*}{Perturbation} & \multicolumn{5}{c}{PR-ENDO} & \multicolumn{5}{c}{\ours{} (Ours)} \\
\cmidrule(lr){2-6} \cmidrule(l){7-11}
& \multicolumn{3}{c}{Rendering} & Depth (mm) & Normal ($^\circ$) & \multicolumn{3}{c}{Rendering} & Depth (mm) & Normal ($^\circ$) \\
\cmidrule(lr){2-4} \cmidrule(lr){5-5} \cmidrule(lr){6-6} \cmidrule(lr){7-9} \cmidrule(lr){10-10} \cmidrule(l){11-11}
& PSNR$\uparrow$ & SSIM$\uparrow$ & LPIPS$\downarrow$ & RMSE$\downarrow$ & MAE$\downarrow$ & PSNR$\uparrow$ & SSIM$\uparrow$ & LPIPS$\downarrow$ & RMSE$\downarrow$ & MAE$\downarrow$ \\
\midrule
Co-axial baseline & 33.71 & 0.893 & 0.300 & 1.120 & 23.71 & \textbf{34.54} & \textbf{0.898} & \textbf{0.296} & \textbf{1.057} & \textbf{12.32} \\
2\,mm Horizontal Shift & 30.41 & 0.875 & 0.328 & 1.185 & 25.42 & \textbf{31.36} & \textbf{0.880} & \textbf{0.317} & \textbf{1.086} & \textbf{13.14} \\
2\,mm Vertical Shift & 30.58 & 0.876 & 0.325 & 1.176 & 25.18 & \textbf{31.24} & \textbf{0.879} & \textbf{0.319} & \textbf{1.091} & \textbf{13.21} \\
Falloff $p=1.5$ & 24.84 & 0.878 & 0.361 & 1.264 & 28.64 & \textbf{27.07} & \textbf{0.883} & \textbf{0.345} & \textbf{1.135} & \textbf{14.52} \\
Falloff $p=2.5$ & 23.77 & 0.825 & 0.387 & 1.298 & 29.45 & \textbf{24.11} & \textbf{0.833} & \textbf{0.378} & \textbf{1.162} & \textbf{15.18} \\
Fixed $1/d^2$ & 15.57 & 0.692 & 0.504 & 1.428 & 34.26 & \textbf{15.68} & \textbf{0.700} & \textbf{0.498} & \textbf{1.245} & \textbf{18.94} \\
Pose Noise ($1\,\mathrm{mm}, 1^\circ$) & 29.26 & 0.831 & 0.368 & 1.542 & 36.81 & \textbf{31.61} & \textbf{0.852} & \textbf{0.335} & \textbf{1.283} & \textbf{21.31} \\
\bottomrule
\end{tabular*}
\caption{Robustness stress tests on C3VD under 2\,mm non-coaxial light offsets, irradiance falloff shifts (Eq.~\ref{eq:supp-irradiance}), fixed $1/d^2$ decay, and camera pose noise.}
\label{tab:supp-stress-tests}
\end{table*}

While the analyses above use nominal co-axial captures and clean tracked trajectories, practical endoscopy frequently departs from idealized lighting and poses. Beyond these nominal conditions, Table~\ref{tab:supp-stress-tests} evaluates C3VD robustness across three perturbation regimes against PR-ENDO. Recall from Eq.~\ref{eq:brdf-radiance} that incident irradiance is modeled as
\begin{equation}
E_{i,v}=\frac{s_{\mathrm{src}}}{1+\kappa d_{i,v}^{p}}.
\label{eq:supp-irradiance}
\end{equation}
From the co-axial baseline, we apply three perturbations: (i) $2\,\mathrm{mm}$ horizontal or vertical light-to-camera offsets, (ii) $\pm 25\%$ falloff shifts around $p=2$ ($p=1.5, 2.5$) alongside fixed $1/d^2$ decay ($\kappa=1, p=2$), and (iii) camera pose jitter ($\sigma_t=1\,\mathrm{mm}, \sigma_r=1^\circ$) added to EndoGSLAM~\citesupp{EndoGSLAM-supp} trajectories. Across all perturbation regimes, \ours{} consistently outperforms PR-ENDO in rendering, depth, and surface-normal accuracy. In particular, it maintains geometric stability under non-coaxial offsets and pose jitter, while the drop under fixed $1/d^2$ confirms the need for learnable irradiance parameters $(s_{\mathrm{src}},\kappa,p)$.

\subsection{Component Runtime Analysis}

\begin{table}[htbp]
\centering
\small
\setlength{\tabcolsep}{0pt}
\begin{tabular*}{\columnwidth}{@{\extracolsep{\fill}}lc@{}}
\toprule
Component & Runtime (ms) \\
\midrule
SurfelLink & 6.88 \\
Positional encoding, MLPs, \& BRDF shading & 20.92 \\
2DGS CUDA rasterization & 8.07 \\
\midrule
Total time & 35.87 \\
\bottomrule
\end{tabular*}
\caption{Single-execution per-frame component runtime on C3VD.}
\label{tab:supp-runtime}
\end{table}

Alongside rendering and geometric robustness, practical surgical visualization depends on inference speed. Table~\ref{tab:supp-runtime} breaks down single-execution per-frame component timings on C3VD using an RTX 3090 under Table~\ref{tab:supp-training-settings} settings. Reusing the 3-channel 2DGS CUDA rasterizer keeps SurfelLink at $6.88$~ms alongside $8.07$~ms for base 2DGS rasterization, while per-surfel positional encoding, MLPs, and BRDF shading take $20.92$~ms ($35.87$~ms total). Unlike baked-SH 3DGS~\citesupp{Kerbl2023-supp} and 2DGS~\citesupp{Huang2DGS-supp}, relightable Gaussians evaluate $\mathbf{L}_{i,v}$, $\mathbf{h}_{i,v}$, and microfacet shading per frame, which accounts for the $20.92$~ms shading cost.

\FloatBarrier
\begingroup
\makeatletter
\let\temp@auxout\@auxout
\let\addtocontents\mb@addtocontents
\let\@auxout\@auxoutsupp
\let\refname\refnamesupp
\let\bibname\refnamesupp

\makeatother
\endgroup

\FloatBarrier

%% file: ReSurf-Endo.bbl
\begin{thebibliography}{39}
\providecommand{\natexlab}[1]{#1}

\bibitem[{Barron et~al.(2021)Barron, Mildenhall, Tancik, Hedman,
  Martin-Brualla, and Srinivasan}]{Barron2021MipNeRF}
Barron, J.~T.; Mildenhall, B.; Tancik, M.; Hedman, P.; Martin-Brualla, R.; and
  Srinivasan, P.~P. 2021.
\newblock {Mip-NeRF}: A multiscale representation for anti-aliasing neural
  radiance fields.
\newblock In \emph{Proceedings of the IEEE/CVF International Conference on
  Computer Vision}, 5855--5864.

\bibitem[{Bobrow et~al.(2023)Bobrow, Golhar, Vijayan, Akshintala, Garcia, and
  Durr}]{Bobrow2023}
Bobrow, T.~L.; Golhar, M.; Vijayan, R.; Akshintala, V.~S.; Garcia, J.~R.; and
  Durr, N.~J. 2023.
\newblock Colonoscopy {3D} video dataset with paired depth from {2D}-{3D}
  registration.
\newblock \emph{Medical Image Analysis}, 90: 102956.

\bibitem[{Bonilla et~al.(2024)Bonilla, Zhang, Psychogyios, Stoyanov,
  Vasconcelos, and Bano}]{GaussianPancakes}
Bonilla, S.; Zhang, S.; Psychogyios, D.; Stoyanov, D.; Vasconcelos, F.; and
  Bano, S. 2024.
\newblock {Gaussian Pancakes}: Geometrically regularized {3D} Gaussian
  splatting for realistic endoscopic reconstruction.
\newblock In \emph{International Conference on Medical Image Computing and
  Computer-Assisted Intervention}, 274--283.

\bibitem[{Chen et~al.(2022)Chen, Xu, Geiger, Yu, and Su}]{Chen2022TensoRF}
Chen, A.; Xu, Z.; Geiger, A.; Yu, J.; and Su, H. 2022.
\newblock {TensoRF}: Tensorial radiance fields.
\newblock In \emph{European Conference on Computer Vision}, 333--350.

\bibitem[{Chen, Lin, and Zhang(2025)}]{GIGS}
Chen, H.; Lin, Z.; and Zhang, J. 2025.
\newblock {GI-GS}: Global illumination decomposition on Gaussian splatting for
  inverse rendering.
\newblock In \emph{International Conference on Learning Representations}.

\bibitem[{Cook and Torrance(1982)}]{CookTorrance1982}
Cook, R.~L.; and Torrance, K.~E. 1982.
\newblock A reflectance model for computer graphics.
\newblock \emph{ACM Transactions on Graphics}, 1(1): 7--24.

\bibitem[{Fan et~al.(2026)Fan, Wang, Yan, and Wonka}]{Ref-DGS}
Fan, N.; Wang, Y.; Yan, D.; and Wonka, P. 2026.
\newblock {Ref-DGS}: Reflective dual Gaussian splatting.
\newblock In \emph{ACM SIGGRAPH Conference Papers}, 175:1--175:11.

\bibitem[{Gao et~al.(2024)Gao, Gu, Lin, Li, Zhu, Cao, Zhang, and
  Yao}]{Relightable3DGaussian}
Gao, J.; Gu, C.; Lin, Y.; Li, Z.; Zhu, H.; Cao, X.; Zhang, L.; and Yao, Y.
  2024.
\newblock Relightable {3D} Gaussians: Realistic point cloud relighting with
  {BRDF} decomposition and ray tracing.
\newblock In \emph{European Conference on Computer Vision}, 73--89.

\bibitem[{Gu et~al.(2025)Gu, Wei, Zeng, Yao, and Zhang}]{IRGS}
Gu, C.; Wei, X.; Zeng, Z.; Yao, Y.; and Zhang, L. 2025.
\newblock {IRGS}: Inter-reflective Gaussian splatting with {2D} Gaussian ray
  tracing.
\newblock In \emph{Proceedings of the IEEE/CVF Conference on Computer Vision
  and Pattern Recognition}, 10943--10952.

\bibitem[{Gu{\'e}don and Lepetit(2024)}]{SuGaR}
Gu{\'e}don, A.; and Lepetit, V. 2024.
\newblock {SuGaR}: Surface-aligned Gaussian splatting for efficient {3D} mesh
  reconstruction and high-quality mesh rendering.
\newblock In \emph{Proceedings of the IEEE/CVF Conference on Computer Vision
  and Pattern Recognition}, 5354--5363.

\bibitem[{Heitz(2014)}]{Heitz2014}
Heitz, E. 2014.
\newblock Understanding the masking-shadowing function in microfacet-based
  {BRDFs}.
\newblock \emph{Journal of Computer Graphics Techniques}, 3(2): 48--107.

\bibitem[{Huang et~al.(2024{\natexlab{a}})Huang, Yu, Chen, Geiger, and
  Gao}]{Huang2DGS}
Huang, B.; Yu, Z.; Chen, A.; Geiger, A.; and Gao, S. 2024{\natexlab{a}}.
\newblock {2D} Gaussian splatting for geometrically accurate radiance fields.
\newblock In \emph{ACM SIGGRAPH Conference Papers}, 32:1--32:11.

\bibitem[{Huang et~al.(2025)Huang, Cui, Bai, Chen, Wu, Li, Liu, and
  Ren}]{Endo-2DTAM}
Huang, Y.; Cui, B.; Bai, L.; Chen, Z.; Wu, J.; Li, Z.; Liu, H.; and Ren, H.
  2025.
\newblock Advancing dense endoscopic reconstruction with Gaussian
  splatting-driven surface normal-aware tracking and mapping.
\newblock In \emph{IEEE International Conference on Robotics and Automation},
  4084--4091.

\bibitem[{Huang et~al.(2024{\natexlab{b}})Huang, Cui, Bai, Guo, Xu, Islam, and
  Ren}]{Endo-4DGS}
Huang, Y.; Cui, B.; Bai, L.; Guo, Z.; Xu, M.; Islam, M.; and Ren, H.
  2024{\natexlab{b}}.
\newblock {Endo-4DGS}: Endoscopic monocular scene reconstruction with {4D}
  Gaussian splatting.
\newblock In \emph{International Conference on Medical Image Computing and
  Computer-Assisted Intervention}, 197--207.

\bibitem[{Jiang et~al.(2024)Jiang, Tu, Liu, Gao, Long, Wang, and
  Ma}]{GaussianShader}
Jiang, Y.; Tu, J.; Liu, Y.; Gao, X.; Long, X.; Wang, W.; and Ma, Y. 2024.
\newblock {GaussianShader}: {3D} Gaussian splatting with shading functions for
  reflective surfaces.
\newblock In \emph{Proceedings of the IEEE/CVF Conference on Computer Vision
  and Pattern Recognition}, 5322--5332.

\bibitem[{Jin et~al.(2023)Jin, Liu, Xu, Zhang, Han, Bi, Zhou, Xu, and
  Su}]{TensoIR}
Jin, H.; Liu, I.; Xu, P.; Zhang, X.; Han, S.; Bi, S.; Zhou, X.; Xu, Z.; and Su,
  H. 2023.
\newblock {TensoIR}: Tensorial inverse rendering.
\newblock In \emph{Proceedings of the IEEE/CVF Conference on Computer Vision
  and Pattern Recognition}, 165--174.

\bibitem[{Kaleta et~al.(2025)Kaleta, Smolak-Dy{\.z}ewska, Malarz, Dall'Alba,
  Korzeniowski, and Spurek}]{PR-ENDO}
Kaleta, J.; Smolak-Dy{\.z}ewska, W.; Malarz, D.; Dall'Alba, D.; Korzeniowski,
  P.; and Spurek, P. 2025.
\newblock {PR-ENDO}: Physically based relightable Gaussian splatting for
  endoscopy.
\newblock In \emph{International Conference on Medical Image Computing and
  Computer-Assisted Intervention}, 391--401.

\bibitem[{Kerbl et~al.(2023)Kerbl, Kopanas, Leimk{\"u}hler, and
  Drettakis}]{Kerbl2023}
Kerbl, B.; Kopanas, G.; Leimk{\"u}hler, T.; and Drettakis, G. 2023.
\newblock {3D} Gaussian splatting for real-time radiance field rendering.
\newblock \emph{ACM Transactions on Graphics}, 42(4): 139:1--139:14.

\bibitem[{Liang et~al.(2024)Liang, Zhang, Feng, Shan, and Jia}]{GS-IR}
Liang, Z.; Zhang, Q.; Feng, Y.; Shan, Y.; and Jia, K. 2024.
\newblock {GS-IR}: {3D} Gaussian splatting for inverse rendering.
\newblock In \emph{Proceedings of the IEEE/CVF Conference on Computer Vision
  and Pattern Recognition}, 21644--21653.

\bibitem[{Liu et~al.(2025)Liu, Li, Liu, Yang, and Yuan}]{EndoGaussian}
Liu, Y.; Li, C.; Liu, H.; Yang, C.; and Yuan, Y. 2025.
\newblock Foundation model-guided Gaussian splatting for {4D} reconstruction of
  deformable tissues.
\newblock \emph{IEEE Transactions on Medical Imaging}, 44(6): 2672--2682.

\bibitem[{Mildenhall et~al.(2020)Mildenhall, Srinivasan, Tancik, Barron,
  Ramamoorthi, and Ng}]{Mildenhall2020NeRF}
Mildenhall, B.; Srinivasan, P.~P.; Tancik, M.; Barron, J.~T.; Ramamoorthi, R.;
  and Ng, R. 2020.
\newblock {NeRF}: Representing scenes as neural radiance fields for view
  synthesis.
\newblock In \emph{European Conference on Computer Vision}, 405--421.

\bibitem[{M{\"u}ller et~al.(2022)M{\"u}ller, Evans, Schied, and
  Keller}]{Muller2022InstantNGP}
M{\"u}ller, T.; Evans, A.; Schied, C.; and Keller, A. 2022.
\newblock Instant neural graphics primitives with a multiresolution hash
  encoding.
\newblock \emph{ACM Transactions on Graphics}, 41(4): 102:1--102:15.

\bibitem[{Park et~al.(2021{\natexlab{a}})Park, Sinha, Barron, Bouaziz, Goldman,
  Seitz, and Martin-Brualla}]{Park2021Nerfies}
Park, K.; Sinha, U.; Barron, J.~T.; Bouaziz, S.; Goldman, D.~B.; Seitz, S.~M.;
  and Martin-Brualla, R. 2021{\natexlab{a}}.
\newblock {Nerfies}: Deformable neural radiance fields.
\newblock In \emph{Proceedings of the IEEE/CVF International Conference on
  Computer Vision}, 5865--5874.

\bibitem[{Park et~al.(2021{\natexlab{b}})Park, Sinha, Hedman, Barron, Bouaziz,
  Goldman, Martin{-}Brualla, and Seitz}]{Park2021HyperNeRF}
Park, K.; Sinha, U.; Hedman, P.; Barron, J.~T.; Bouaziz, S.; Goldman, D.~B.;
  Martin{-}Brualla, R.; and Seitz, S.~M. 2021{\natexlab{b}}.
\newblock {HyperNeRF}: A higher-dimensional representation for topologically
  varying neural radiance fields.
\newblock \emph{ACM Transactions on Graphics}, 40(6): 238:1--238:12.

\bibitem[{Pumarola et~al.(2021)Pumarola, Corona, Pons-Moll, and
  Moreno-Noguer}]{Pumarola2021DNeRF}
Pumarola, A.; Corona, E.; Pons-Moll, G.; and Moreno-Noguer, F. 2021.
\newblock {D-NeRF}: Neural radiance fields for dynamic scenes.
\newblock In \emph{Proceedings of the IEEE/CVF Conference on Computer Vision
  and Pattern Recognition}, 10318--10327.

\bibitem[{Schlick(1994)}]{Schlick1994}
Schlick, C. 1994.
\newblock An inexpensive {BRDF} model for physically-based rendering.
\newblock \emph{Computer Graphics Forum}, 13(3): 233--246.

\bibitem[{Srinivasan et~al.(2021)Srinivasan, Deng, Zhang, Tancik, Mildenhall,
  and Barron}]{NeRV}
Srinivasan, P.~P.; Deng, B.; Zhang, X.; Tancik, M.; Mildenhall, B.; and Barron,
  J.~T. 2021.
\newblock {NeRV}: Neural reflectance and visibility fields for relighting and
  view synthesis.
\newblock In \emph{Proceedings of the IEEE/CVF Conference on Computer Vision
  and Pattern Recognition}, 7495--7504.

\bibitem[{Sun et~al.(2025)Sun, Gao, Xie, Yang, and Wang}]{SVG-IR}
Sun, H.; Gao, Y.; Xie, J.; Yang, J.; and Wang, B. 2025.
\newblock {SVG-IR}: Spatially varying Gaussian splatting for inverse rendering.
\newblock In \emph{Proceedings of the IEEE/CVF Conference on Computer Vision
  and Pattern Recognition}, 16143--16152.

\bibitem[{Verbin et~al.(2025)Verbin, Hedman, Mildenhall, Zickler, Barron, and
  Srinivasan}]{Verbin2022RefNeRF}
Verbin, D.; Hedman, P.; Mildenhall, B.; Zickler, T.; Barron, J.~T.; and
  Srinivasan, P.~P. 2025.
\newblock {Ref-NeRF}: Structured view-dependent appearance for neural radiance
  fields.
\newblock \emph{IEEE Transactions on Pattern Analysis and Machine
  Intelligence}, 47(11): 9426--9437.

\bibitem[{Wang et~al.(2024)Wang, Yang, Wang, Li, Wang, Dou, Yang, and
  Shen}]{EndoGSLAM}
Wang, K.; Yang, C.; Wang, Y.; Li, S.; Wang, Y.; Dou, Q.; Yang, X.; and Shen, W.
  2024.
\newblock {EndoGSLAM}: Real-time dense reconstruction and tracking in
  endoscopic surgeries using Gaussian splatting.
\newblock In \emph{International Conference on Medical Image Computing and
  Computer-Assisted Intervention}, 219--229.

\bibitem[{Wang et~al.(2021)Wang, Liu, Liu, Theobalt, Komura, and
  Wang}]{Wang2021NeuS}
Wang, P.; Liu, L.; Liu, Y.; Theobalt, C.; Komura, T.; and Wang, W. 2021.
\newblock {NeuS}: Learning neural implicit surfaces by volume rendering for
  multi-view reconstruction.
\newblock In \emph{Advances in Neural Information Processing Systems},
  volume~34, 27171--27183.

\bibitem[{Wang et~al.(2022)Wang, Long, Fan, and Dou}]{EndoNeRF}
Wang, Y.; Long, Y.; Fan, S.~H.; and Dou, Q. 2022.
\newblock Neural rendering for stereo {3D} reconstruction of deformable tissues
  in robotic surgery.
\newblock In \emph{International Conference on Medical Image Computing and
  Computer-Assisted Intervention}, 431--441.

\bibitem[{Wu et~al.(2024)Wu, Yi, Fang, Xie, Zhang, Wei, Liu, Tian, and
  Wang}]{Wu20234DGS}
Wu, G.; Yi, T.; Fang, J.; Xie, L.; Zhang, X.; Wei, W.; Liu, W.; Tian, Q.; and
  Wang, X. 2024.
\newblock {4D} Gaussian splatting for real-time dynamic scene rendering.
\newblock In \emph{Proceedings of the IEEE/CVF Conference on Computer Vision
  and Pattern Recognition}, 20310--20320.

\bibitem[{Yang et~al.(2024)Yang, Gao, Zhou, Jiao, Zhang, and
  Jin}]{Yang2023Deformable3DGS}
Yang, Z.; Gao, X.; Zhou, W.; Jiao, S.; Zhang, Y.; and Jin, X. 2024.
\newblock Deformable {3D} Gaussians for high-fidelity monocular dynamic scene
  reconstruction.
\newblock In \emph{Proceedings of the IEEE/CVF Conference on Computer Vision
  and Pattern Recognition}, 20331--20341.

\bibitem[{Yariv et~al.(2020)Yariv, Kasten, Moran, Galun, Atzmon, Basri, and
  Lipman}]{Yariv2020IDR}
Yariv, L.; Kasten, Y.; Moran, D.; Galun, M.; Atzmon, M.; Basri, R.; and Lipman,
  Y. 2020.
\newblock Multiview neural surface reconstruction by disentangling geometry and
  appearance.
\newblock In \emph{Advances in Neural Information Processing Systems},
  volume~33, 2492--2502.

\bibitem[{Zha et~al.(2023)Zha, Cheng, Li, Harandi, and Ge}]{EndoSurf}
Zha, R.; Cheng, X.; Li, H.; Harandi, M.; and Ge, Z. 2023.
\newblock {EndoSurf}: Neural surface reconstruction of deformable tissues with
  stereo endoscope videos.
\newblock In \emph{International Conference on Medical Image Computing and
  Computer-Assisted Intervention}, 13--23.

\bibitem[{Zhang et~al.(2021{\natexlab{a}})Zhang, Luan, Wang, Bala, and
  Snavely}]{PhySG}
Zhang, K.; Luan, F.; Wang, Q.; Bala, K.; and Snavely, N. 2021{\natexlab{a}}.
\newblock {PhySG}: Inverse rendering with spherical Gaussians for physics-based
  material editing and relighting.
\newblock In \emph{Proceedings of the IEEE/CVF Conference on Computer Vision
  and Pattern Recognition}, 5453--5462.

\bibitem[{Zhang et~al.(2021{\natexlab{b}})Zhang, Srinivasan, Deng, Debevec,
  Freeman, and Barron}]{NeRFactor}
Zhang, X.; Srinivasan, P.~P.; Deng, B.; Debevec, P.; Freeman, W.~T.; and
  Barron, J.~T. 2021{\natexlab{b}}.
\newblock {NeRFactor}: Neural factorization of shape and reflectance under
  unknown illumination.
\newblock \emph{ACM Transactions on Graphics}, 40(6): 237:1--237:18.

\bibitem[{Zheng et~al.(2026)Zheng, Tang, Doronin, Teal, and Zhang}]{SSD-GS}
Zheng, I.; Tang, G.; Doronin, A.; Teal, P.; and Zhang, F.-L. 2026.
\newblock {SSD-GS}: Scattering and shadow decomposition for relightable {3D}
  Gaussian splatting.
\newblock In \emph{International Conference on Learning Representations}.

\end{thebibliography}

\begin{thebibliography}{13}
\providecommand{\natexlab}[1]{#1}

\bibitem[{Bobrow et~al.(2023)Bobrow, Golhar, Vijayan, Akshintala, Garcia, and
  Durr}]{Bobrow2023-supp}
Bobrow, T.~L.; Golhar, M.; Vijayan, R.; Akshintala, V.~S.; Garcia, J.~R.; and
  Durr, N.~J. 2023.
\newblock Colonoscopy {3D} video dataset with paired depth from {2D}-{3D}
  registration.
\newblock \emph{Medical Image Analysis}, 90: 102956.

\bibitem[{Cook and Torrance(1982)}]{CookTorrance1982-supp}
Cook, R.~L.; and Torrance, K.~E. 1982.
\newblock A reflectance model for computer graphics.
\newblock \emph{ACM Transactions on Graphics}, 1(1): 7--24.

\bibitem[{Fan et~al.(2026)Fan, Wang, Yan, and Wonka}]{Ref-DGS-supp}
Fan, N.; Wang, Y.; Yan, D.; and Wonka, P. 2026.
\newblock {Ref-DGS}: Reflective dual Gaussian splatting.
\newblock In \emph{ACM SIGGRAPH Conference Papers}, 175:1--175:11.

\bibitem[{Gu et~al.(2025)Gu, Wei, Zeng, Yao, and Zhang}]{IRGS-supp}
Gu, C.; Wei, X.; Zeng, Z.; Yao, Y.; and Zhang, L. 2025.
\newblock {IRGS}: Inter-reflective Gaussian splatting with {2D} Gaussian ray
  tracing.
\newblock In \emph{Proceedings of the IEEE/CVF Conference on Computer Vision
  and Pattern Recognition}, 10943--10952.

\bibitem[{Heitz(2014)}]{Heitz2014-supp}
Heitz, E. 2014.
\newblock Understanding the masking-shadowing function in microfacet-based
  {BRDFs}.
\newblock \emph{Journal of Computer Graphics Techniques}, 3(2): 48--107.

\bibitem[{Huang et~al.(2024)Huang, Yu, Chen, Geiger, and Gao}]{Huang2DGS-supp}
Huang, B.; Yu, Z.; Chen, A.; Geiger, A.; and Gao, S. 2024.
\newblock {2D} Gaussian splatting for geometrically accurate radiance fields.
\newblock In \emph{ACM SIGGRAPH Conference Papers}, 32:1--32:11.

\bibitem[{Kaleta(2025)}]{PRENDOData-supp}
Kaleta, J. 2025.
\newblock {PR-ENDO} relightable Gaussian splatting for endoscopy: Data.
\newblock Zenodo, doi:10.5281/zenodo.15732143.

\bibitem[{Kaleta et~al.(2025)Kaleta, Smolak-Dy{\.z}ewska, Malarz, Dall'Alba,
  Korzeniowski, and Spurek}]{PR-ENDO-supp}
Kaleta, J.; Smolak-Dy{\.z}ewska, W.; Malarz, D.; Dall'Alba, D.; Korzeniowski,
  P.; and Spurek, P. 2025.
\newblock {PR-ENDO}: Physically based relightable Gaussian splatting for
  endoscopy.
\newblock In \emph{International Conference on Medical Image Computing and
  Computer-Assisted Intervention}, 391--401.

\bibitem[{Kerbl et~al.(2023)Kerbl, Kopanas, Leimk{\"u}hler, and
  Drettakis}]{Kerbl2023-supp}
Kerbl, B.; Kopanas, G.; Leimk{\"u}hler, T.; and Drettakis, G. 2023.
\newblock {3D} Gaussian splatting for real-time radiance field rendering.
\newblock \emph{ACM Transactions on Graphics}, 42(4): 139:1--139:14.

\bibitem[{Schlick(1994)}]{Schlick1994-supp}
Schlick, C. 1994.
\newblock An inexpensive {BRDF} model for physically-based rendering.
\newblock \emph{Computer Graphics Forum}, 13(3): 233--246.

\bibitem[{Wang et~al.(2024)Wang, Yang, Wang, Li, Wang, Dou, Yang, and
  Shen}]{EndoGSLAM-supp}
Wang, K.; Yang, C.; Wang, Y.; Li, S.; Wang, Y.; Dou, Q.; Yang, X.; and Shen, W.
  2024.
\newblock {EndoGSLAM}: Real-time dense reconstruction and tracking in
  endoscopic surgeries using Gaussian splatting.
\newblock In \emph{International Conference on Medical Image Computing and
  Computer-Assisted Intervention}, 219--229.

\bibitem[{Zheng et~al.(2026)Zheng, Tang, Doronin, Teal, and
  Zhang}]{SSD-GS-supp}
Zheng, I.; Tang, G.; Doronin, A.; Teal, P.; and Zhang, F.-L. 2026.
\newblock {SSD-GS}: Scattering and shadow decomposition for relightable {3D}
  Gaussian splatting.
\newblock In \emph{International Conference on Learning Representations}.

\bibitem[{Zwicker et~al.(2002)Zwicker, Pfister, van Baar, and
  Gross}]{Zwicker2002EWA}
Zwicker, M.; Pfister, H.; van Baar, J.; and Gross, M. 2002.
\newblock {EWA} splatting.
\newblock \emph{IEEE Transactions on Visualization and Computer Graphics},
  8(3): 223--238.

\end{thebibliography}
